\documentclass[letterpaper]{article}
\usepackage{aaai2027}
\usepackage[hyphens]{url}
\usepackage{graphicx}
\usepackage{natbib}
\usepackage{caption}
\usepackage{algorithm}
\usepackage{algpseudocode}

\usepackage{newfloat}
\usepackage{listings}
\DeclareCaptionStyle{ruled}{labelfont=normalfont,labelsep=colon,strut=off}
\floatstyle{ruled}
\newfloat{listing}{tb}{lst}{}
\floatname{listing}{Listing}

\usepackage{booktabs}
\usepackage{makecell}
\usepackage{multirow}
\usepackage{amsfonts}
\usepackage{nicefrac}
\usepackage{microtype}
\usepackage{xcolor}

\usepackage{amsmath}
\usepackage{amssymb}
\usepackage{pifont}
\usepackage{subfig}
\usepackage{tcolorbox}
\newtcolorbox{promptbox}[1]{
  colback=white,
  colframe=gray!75,
  colbacktitle=gray!75,
  coltitle=white,
  title={#1},
  fonttitle=\bfseries,
  fontupper=\scriptsize,
  boxrule=0.8pt,
  arc=2mm,
  outer arc=2mm,
  left=3mm,
  right=3mm,
  top=2mm,
  bottom=2mm,
  before skip=6pt,
  after skip=6pt
}

\usepackage{tabularx}

\newcommand{\ie}{\textit{i.e.}}
\newcommand{\eg}{\textit{e.g.}}

\definecolor{DarkRed}{RGB}{178,34,34}

\title{RootReasoner: Root Cause Analysis with Self-Rectified LLMs}
\author{
  Pengcheng Zhang\equalcontrib, Hui He\equalcontrib,
  Yi Zhang, David Lo, Debin Gao, Guansong Pang\corresponding
}
\affiliations{
  Centre on Security, Mobile Applications and Cryptography, \\ School of Computing and Information Systems, Singapore Management University\\
  \{pczhang, huihe, zhangyi, davidlo, dbgao, gspang\}@smu.edu.sg
}

\begin{document}
\maketitle

\begin{abstract}

  Despite significant advances in reasoning capabilities, large language models (LLMs) still struggle to reason over heterogeneous multi-source telemetry streams and integrate diagnostic evidence across long temporal horizons in root cause analysis (RCA). Consequently, LLMs often lack the reliable reasoning processes necessary for accurate failure diagnosis. While a straightforward solution is to use large-scale, fine-grained, human-annotated reasoning data to adapt LLMs for RCA, generating such supervision data is prohibitively costly.
  In this paper, we propose \textbf{RootReasoner}, a novel LLM reasoning framework for RCA, which synthesizes RCA-structured reasoning rationale with fine-grained distribution optimization-based self-rectification to address these challenges.
  The basis of RootReasoner is a novel \textbf{RCA-specific rationale chain-of-thought (CoT)} schema that decomposes the reasoning over the long-horizon, heterogeneous telemetry into a sequence of progressive, system-transferable stages
  for RCA.
  To ensure reliable execution under this reasoning schema, a fine-grained \textbf{self-rectification mechanism} is further introduced to directly optimize token-level distributions throughout the generated reasoning trajectory.
  Together, RootReasoner offers a principled approach for reliable RCA reasoning without requiring human-annotated reasoning data.
  Extensive experiments on four datasets from diverse RCA domains show that RootReasoner substantially outperforms conventional and LLM-based methods in root cause diagnosis and localization, delivering average gains of 16.96\%, 27.05\%, and 23.98\% in location accuracy, type accuracy, and macro-F1, respectively.

\end{abstract}

\begin{links}
  \link{Code}{https://github.com/mala-lab/RootReasoner}
\end{links}

\section{Introduction}

\begin{figure}[!t]
  \centering
  \includegraphics[width=\linewidth]{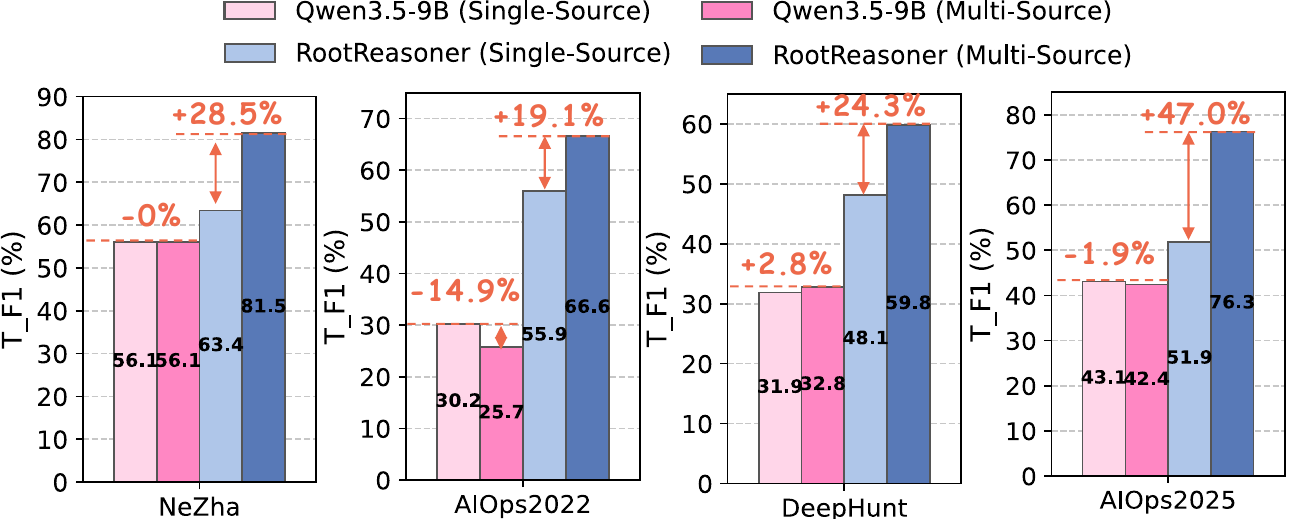}
  \caption{Root-cause type F1 (T\_F1) comparison between RootReasoner and its base model Qwen3.5-9B using single- and multi-source telemetry. RootReasoner consistently benefits from multi-source evidence, whereas Qwen3.5-9B fails to exploit it effectively or even suffers degradation.}
  \label{fig:intro}
\end{figure}

Failures in software systems can cause prolonged service disruptions and substantial economic losses, making root cause analysis (RCA) essential across software services~\cite{nezha}, financial platforms~\cite{practical}, and telecommunication systems~\cite{simple}. Given an observed incident, RCA seeks to identify the underlying failure type and localize its originating component. As diagnostic evidence is typically fragmented across long temporal horizons of heterogeneous telemetry streams, \textit{i.e.}, metrics~\cite{timeradar}, logs, and traces, accurate RCA is a critical yet highly challenging task in real-world operational systems~\cite{nezha,trinityrcl}.

Conventional RCA methods~\cite{microrca,speclog,microrank,microdiag,faultinsight,logrca,robustrcd} typically begin with operating on a single telemetry source and subsequently identify suspicious components through techniques such as dependency-graph analysis~\cite{microhecl} and causal discovery~\cite{causalinference,causalrca}. These methods fall short in jointly leveraging complementary evidence across metrics, logs, and traces~\cite{openrca}. Although recent methods have begun to integrate multiple telemetry sources for more comprehensive RCA~\cite{nezha,trinityrcl,lagrca}, such integration often relies on specialized, system-dependent designs, lacking a unified understanding of the diagnostic evidence carried by large-scale heterogeneous telemetry.

Large language models (LLMs) offer a promising alternative for reasoning over heterogeneous telemetry~\cite{openrca,logreasoner,foundroot}. Some early studies~\cite{realtcd,autonomous} employ LLMs as information collectors and centralized analyzers. Agent-based approaches, such as RCAgent~\cite{rcagent} and RCA-agent~\cite{openrca}, further equip LLMs with external tools or code execution to retrieve and analyze large-scale telemetry. Although these approaches improve evidence acquisition and aggregation, they leave the RCA-specific reasoning process largely implicit, making it difficult to integrate heterogeneous evidence and conduct long-horizon reasoning. Recent work begins to impose greater structure on this process. LogReasoner~\cite{logreasoner} constructs coarse-to-fine reasoning workflows from troubleshooting flowcharts and expert knowledge, whereas FoundRoot~\cite{foundroot} decomposes metric-based RCA into four goal-directed reasoning stages. However, these methods remain specialized for \textbf{single-source telemetry data} and rely on specific reasoning templates or curated \textbf{human annotations}, limiting their transferability to generalizable, multi-source RCA at scale.
Figure~\ref{fig:intro} further underscores that access to heterogeneous telemetry alone does not guarantee better RCA. Across all four datasets, Qwen3.5-9B~\cite{qwen3.5} with multi-source telemetry fails to improve failure-type identification accuracy over its counterpart with single-source telemetry data. While a straightforward solution is to use fine-grained, human-annotated reasoning data to adapt LLMs for RCA, generating such supervision data on large volumes of multi-source telemetry is prohibitively costly.

In this work, we introduce \textbf{RootReasoner}, a novel RCA reasoning framework that synthesizes RCA-structured reasoning rationale with fine-grained distribution optimization to address these challenges. It consists of two complementary components, \textit{RCA-prior-guided rationale chain-of-thought} (CoT) and \textit{auxiliary-evidence-grounded self-rectification}. The proposed rationale CoT schema organizes diagnosis into a sequence of RCA-specific yet system-transferable stages in an RCA prior (\ie, known root causes in the training data) informed rationalization prompt. These progressive stages enable the model to accumulate cross-modal evidence in long-horizon reasoning. As shown in Figure~\ref{fig:intro}, through this component, RootReasoner consistently translates access to multi-source telemetry into substantial gains in failure-type identification accuracy over single-modality inputs across all datasets. However, specifying the desired reasoning structure alone does not ensure its reliable execution without human-annotated reasoning trajectories.

We therefore further introduce a novel fine-grained self-rectification mechanism based on On-Policy Distillation (OPD)~\cite{opd,miniplm,tip} to address this issue. To make self-distillation corrective, we reuse the training ground-truth labels and a reverse-engineered analysis response as auxiliary RCA evidence for a privileged teacher view of the same base LLM. By conditioning on the auxiliary evidence, the teacher can provide reliable next-token distribution for a student, transforming sparse labels and self-generated analyses into dense, task-oriented supervision during the student's reasoning. Such state-aligned supervision directly addresses local reasoning drift, enabling the model both to adhere to the desired diagnostic process and to recover from intermediate deviations. Together, these two proposed components make RCA reasoning explicitly structured and directly optimizable, without requiring an externally trained teacher model or additional human annotations.
Accordingly, our main contributions are summarized as follows.
\begin{itemize}

  \item We introduce \textbf{RootReasoner}, a self-rectified LLM framework for long-horizon RCA over multi-source telemetry. By transforming sparse task labels and self-generated auxiliary evidence into dense corrective supervision, RootReasoner rectifies local deviations along its reasoning trajectories without requiring human-annotated reasoning data.

  \item RootReasoner comprises two novel components: \textit{RCA-prior-guided rationale CoT} that synthesizes progressive, system-transferable diagnostic trajectories for integrating heterogeneous evidence, and \textit{auxiliary-evidence-grounded self-rectification} that provides dense, state-aligned next-token supervision along the reasoning trajectories. Together, they specify what reasoning is required for RCA and enable the model to execute it reliably.

  \item Experiments on four diverse benchmarks show that RootReasoner consistently outperforms state-of-the-art methods in failure-type identification and source localization, with gains of at least 10\% on challenging datasets and consistent improvements on simpler ones.

\end{itemize}

\section{Related Work}

\paragraph{Conventional RCA.}
Conventional RCA methods are primarily categorized into two paradigms~\cite{trinityrcl}. \textbf{(1) Single-source methods.} Metric-based methods typically follow a two-step process~\cite{microrca,microdiag,faultinsight,robustrcd}: graph construction (\eg, causal discovery~\cite{causalinference,causalrca}, dependency graph analysis~\cite{microhecl}) and candidate ranking (\eg, PageRank or reconstruction~\cite{art}). They aim to identify failure-originating services or resources.
Log sequence-based methods compare event occurrences across normal and failure logs to localize log events or error signatures associated with functional failures~\cite{speclog,logrca}. If only traces are available, RCA exploits request paths and call latencies to localize faulty service operations~\cite{microrank}. \textbf{(2) Multi-source methods.} Recent studies~\cite{nezha,trinityrcl,lagrca} have explored heterogeneous telemetry streams to overcome the limited visibility of any single telemetry source. For example, LagRCA~\cite{lagrca} integrates interaction traces with metrics to recover the time-varying topology among microservices, thereby distinguishing failure origins along actual invocation paths.
In these heterogeneous telemetry settings, RCA objectives vary with operational needs, motivating our focus on a broader range of anomaly types across diverse RCA scenarios.

\paragraph{LLM-based RCA.}
With their strong reasoning and general understanding capabilities, LLMs have emerged as a promising research frontier for leveraging
heterogeneous data in automated RCA. To fully leverage the rich semantic information contained in logs for RCA, researchers have primarily assigned LLMs two roles in the RCA pipeline: direct diagnostic interpretation~\cite{LogConfigLocalizer,autonomous,adaptivelog} and knowledge-enhanced modeling~\cite{knowlog,realtcd}. Furthermore, to dynamically acquire evidence and adapt the troubleshooting process, some agent-based methods have been proposed to leverage tool interaction for metric-based RCA~\cite{dbot} or multi-source RCA~\cite{exploring,openrca,flowofaction}. Despite their effectiveness, these methods fall markedly short of systematically enhancing the deep reasoning capabilities required for RCA. More recently, there have been efforts on building LLMs with structured deep thinking, such as FoundRoot~\cite{foundroot}. However, its exclusive reliance on metric data confines RCA to service-/resource-level localization, thereby limiting its applicability to diverse RCA scenarios.

\paragraph{Distillation-Based Post-Training for Reasoning.}
Distillation provides an effective post-training approach for transferring and refining the reasoning capabilities of LLMs~\cite{onebit}. Classical sequence-level distillation trains a student through SFT on fixed reasoning trajectories~\cite{sequence}, such as those generated by a stronger teacher~\cite{distilbert,autokd}, or by the model itself~\cite{selfdistill,making}. Despite its effectiveness, such supervision remains off-policy, as the student is optimized on static sequences rather than the response induced by its evolving policy. To mitigate the resulting exposure bias, OPD instead samples from the evolving student policy and aligns its token-level distribution with that of a teacher~\cite{opd,miniplm,tip}. Though effective in mathematics and coding, token-level teacher supervision for multi-source RCA remains critically underexplored. RootReasoner bridges this gap by introducing a self-rectified paradigm that progressively refines complex diagnostic reasoning.

\begin{figure*}[!t]
  \centering
  \includegraphics[width=0.9\textwidth]{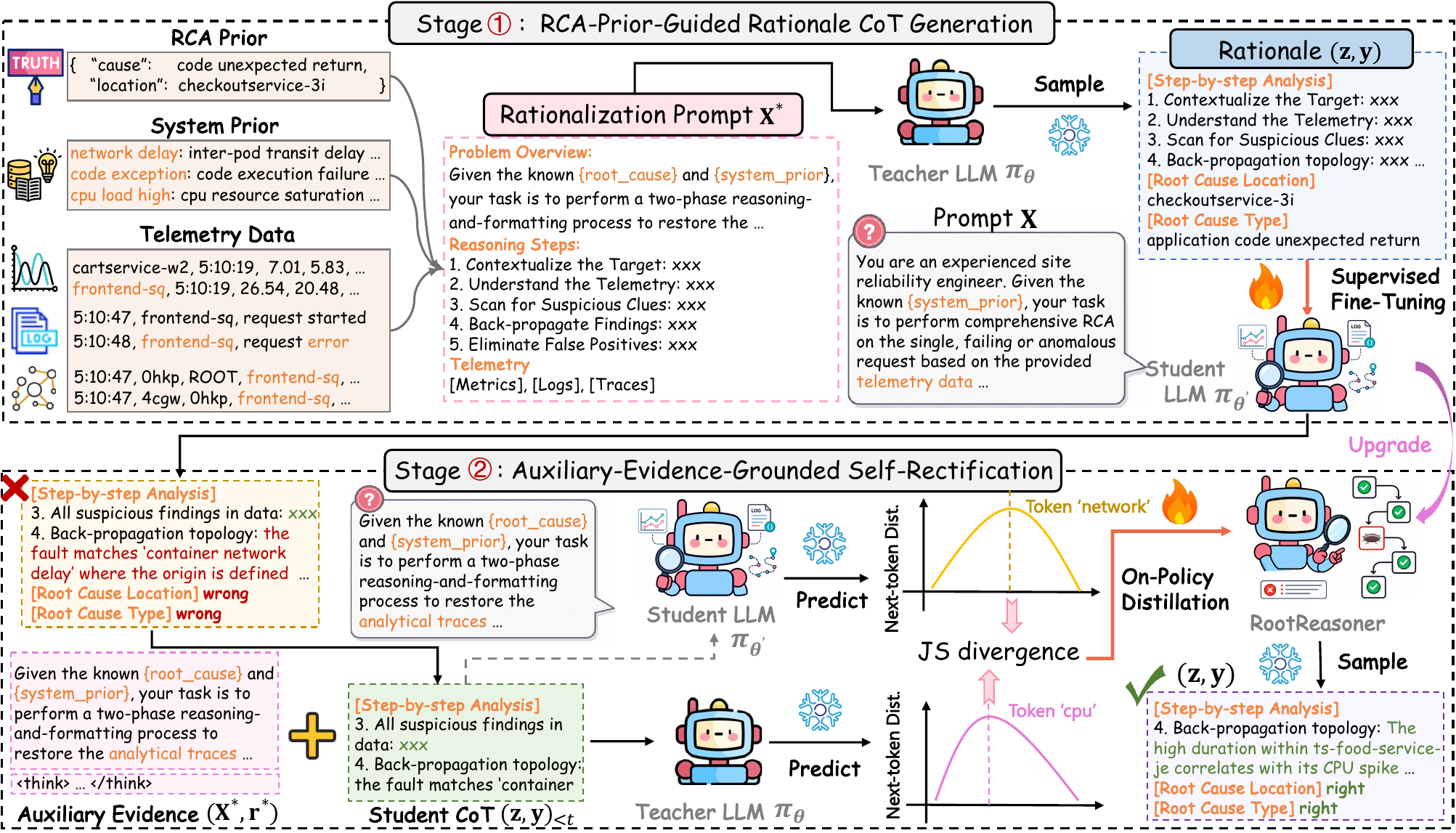}
  \caption{Overview of the proposed RootReasoner. In this two-stage framework, during training, \textcolor{DarkRed}{\ding{172}} \textit{RCA-prior-guided rationale CoT generation} is first performed, where a rationalization prompt $\mathbf{X}^*$ integrates RCA prior, system prior, and multi-source telemetry to guide a teacher LLM $\pi_{\theta}$ in generating RCA-specific rationales for SFT of a student LLM $\pi_{\theta^\prime}$. The resulting student $\pi_{\theta^\prime}$ is then upgraded into our RootReasoner model through \textcolor{DarkRed}{\ding{173}} \textit{auxiliary-evidence-grounded self-rectification}. This is achieved by minimizing the JS divergence between the student’s next-token distributions and those of the frozen teacher conditioned on the student-generated CoT $(\mathbf{z}, \mathbf{y})_{<t}$ and the auxiliary RCA evidence $(\mathbf{X}^*,\mathbf{r}^*)$ from Stage \textcolor{DarkRed}{\ding{172}}. During inference, given a prompt $\mathbf{X}$, the frozen RootReasoner directly produces a structured root-cause result $\mathbf{(z,y)}$.}
  \label{framework}
\end{figure*}

\section{Methodology}

\subsection{Data Formalization}

Microservice systems maintain three types of heterogeneous telemetry data to record their operational status: (1) \textbf{traces} that record the execution path of user requests across services, capturing the flow and timing of operations; (2) \textbf{logs} that provide detailed textual information about events, errors, and operation states; and (3) \textbf{metrics} that offer quantitative measurements periodically, showing the load and resource utilization of system components.

To transform the raw telemetry data in a way that better facilitates the LLM's capability, we draw inspiration from~\cite{nezha} and formalize the telemetry data into a highly compact and inter-correlated structure at the request level. This filters duplicate and irrelevant information from other requests while covering all the system components involved in the request execution, providing a more focused and comprehensive view for an LLM to reason about the root cause. We then combine LLM and manual verification to filter false positive samples. The valid samples are deduplicated and split to train and test sets. The detailed process of data formalization is presented in Appendix \ref{app:experimental_details}.

\paragraph{Problem Definition.} Based on the above data formalization, we define the LLM-based root cause analysis task as a conditional generation problem. Let $\mathbf{X} = \{\mathbf{x}_i, \mathbf{x}_t, \mathbf{x}_l, \mathbf{x}_m\}$ denote the full input context where $\mathbf{x}_i$ denotes the instructions and $\mathbf{x}_t$, $\mathbf{x}_l$, $\mathbf{x}_m$ are the trace, log and metric data, respectively. Instead of directly mapping inputs to outputs, an LLM parameterized by $\theta$ autoregressively generates a reasoning trajectory $\mathbf{z}$, and subsequently infers the root cause type and location labels $\mathbf{y}$. Formally, the full analysis $\left(\mathbf{z}, \mathbf{y}\right)$ is obtained by sampling from the joint probability:
\begin{equation}
  P_{\theta}(\mathbf{z}, \mathbf{y} \mid \mathbf{X}) = P_{\theta}(\mathbf{z} \mid \mathbf{X}) \cdot P_{\theta}(\mathbf{y} \mid \mathbf{X}, \mathbf{z}).
  \label{eq:cot_prob}
\end{equation}

\subsection{Overview of RootReasoner}

To enable faithful LLM reasoning for RCA in a cost-efficient manner, we propose \textbf{RootReasoner}, a two-stage framework that combines RCA-prior-guided rationale CoT generation with auxiliary-evidence-grounded self-rectification. As illustrated in Figure~\ref{framework}, the first stage introduces RCA-specific rationale CoT with rationalization to generate well-structured CoT demonstrations, enabling the SFT of the student LLM to learn a reasoning process tailored for RCA. The second stage further refines the student's reasoning through self-rectification, aligning its token-level distributions with those of a teacher equipped with auxiliary evidence, thereby correcting local deviations along the reasoning trajectory without requiring any human-annotated data of the reasoning process. Together, these two stages enable LLMs to learn and execute effective RCA-specific reasoning processes while avoiding the costly human annotation.

\subsection{RCA-Prior-Guided Rationale CoT Generation}
To create the customized reasoning CoT for RCA, we introduce RCA-prior-guided rationale CoT generation, Stage~\textcolor{DarkRed}{\ding{172}} in Figure~\ref{framework}, that develops an RCA-specific CoT schema and leverages rationalization~\cite{star} to automatically fulfill the reasoning trajectories. This process creates SFT data with RCA-specific CoT that logically deduces root cause types and locations.

RCA-specific reasoning faces the challenge of long-horizon and heterogeneous telemetry data. To tackle these problems, our proposed rationale CoT first decomposes the reasoning into a sequence of progressive RCA-prior-guided steps, including:
\begin{itemize}
  \item \textbf{Target Contextualization} that recalls the prior knowledge of different fault types and their typical manifestations in multi-source telemetry data.

  \item \textbf{Telemetry Understanding} that thoroughly analyzes the provided multi-source data to summarize the system's operations and states and discovers their interdependencies.

  \item \textbf{Suspicion Scanning} that analyzes and identifies all anomalous and suspicious patterns in the long-horizon telemetry data that may indicate any underlying issues.

  \item \textbf{Location Backtracking} that reverses trace trajectories to backpropagate the suspicious findings back to their originating services, nodes, or components to pinpoint the potential root cause locations.

  \item \textbf{Distractor Elimination} that critically evaluates possible root cause candidates, eliminating those that are inconsistent with the observed telemetry data or prior knowledge.

  \item \textbf{Root Cause Conclusion} that summarizes the findings from the previous steps to draw a final conclusion about the root cause type and location of the issue.
\end{itemize}
We then prompt a teacher LLM $\pi_{\theta}$ to fulfill this structure for each request-level data sample, which are subsequently used to create SFT data that trains $\pi_{\theta}$ itself. This formulates a cost-effective process that enhances the LLM's reasoning capabilities for RCA without requiring human-annotated reasoning data.

While rejection sampling~\cite{selfconsistency,restem} is widely used to obtain valid reasoning demonstrations, we find that it is highly inefficient for RCA, as the LLM can hardly generate a valid reasoning trajectory for a given request-level data sample to infer the true root cause type and location. To mitigate this, we propose a rationalization method that prompts the LLM with RCA-prior to generate valid rationale CoTs by a reverse-and-forward process. We establish a rationalization prompt $\mathbf{X}^{\star}$ that first lets $\pi_{\theta}$ extensively explore the correlation between the telemetry data and the true root cause labels, yielding a reverse-engineered analysis response $\mathbf{r}^\star$. We then task $\pi_{\theta}$ to forwardly reconstruct the rationale CoT $(\mathbf{z}, \mathbf{y})$. The process can be formalized as
\begin{equation}
  \begin{aligned}
    \mathbf{r}^{\star} &= \pi_{\theta}(\mathbf{r}^{\star} \mid \mathbf{X}^{\star}), \\
    (\mathbf{z}, \mathbf{y}) &= \pi_{\theta}(\mathbf{z}, \mathbf{y} \mid \mathbf{X}^{\star}, \mathbf{r}^{\star}).
  \end{aligned}
\end{equation}
This rationalization method significantly improves the effectiveness of generating RCA-specific rationale CoTs, enabling the LLM to learn from its own reasoning exploration and enhance its diagnostic capabilities.

By pairing the input context $\mathbf{X}$
with the corresponding rationale CoT $(\mathbf{z}, \mathbf{y})$, we then create SFT data to tune $\pi_{\theta'}$ (a copy of $\pi_{\theta}$) by optimizing the Negative Log-Likelihood loss
\begin{equation}
  \mathcal{L}_{nll}=-\sum_{i=1}^{N}\log P_{\theta'}(\mathbf{z}_{(i)}, \mathbf{y}_{(i)} \mid \mathbf{X}_{(i)}),
\end{equation}
enabling it to learn the intricate relationships between telemetry data and root cause diagnoses. Both the prompt templates of $\mathbf{X}^{\star}$ and $\mathbf{X}$ are presented in Appendix \ref{app:prompt_template}.

While it is possible to conduct rationalization using more powerful proprietary LLMs~\cite{gpt5,gemini2.5}, we focus on open-source LLMs to ensure accessibility and cost-effectiveness. This also avoids the potential risk of data leakage and privacy concerns associated with proprietary models. Our method thus provides a scalable and efficient way to enhance LLMs' reasoning capabilities for RCA without relying on external resources.

\subsection{Auxiliary-Evidence-Grounded Self-Rectification}

While the proposed rational CoT activates the LLM's reasoning capabilities for RCA, it does not guarantee that the generated reasoning is always valid and faithful to the true root cause. In practice, LLMs can still produce suboptimal or hallucinated reasoning steps that do not logically lead to the correct root cause diagnosis, when handling those long-horizon, heterogeneous telemetry data. However, correcting these reasoning errors is costly, as it requires extensive verification and annotation of the reasoning steps, which relies on external resources such as human experts or more powerful LLMs~\cite{logreasoner}.

This motivates us towards a self-rectified approach that optimizes the per-token distribution of the CoT generation by the teacher $\pi_{\theta}$. As in~Figure~\ref{framework} Stage~\textcolor{DarkRed}{\ding{173}}, we enhance $\pi_{\theta}$ with auxiliary evidence to provide token-wise supervision to correct the SFT model $\pi_{\theta'}$ through OPD~\cite{opd}. Taken $\pi_{\theta'}$ as the student model, we sample rollouts from $\pi_{\theta'}$ to obtain raw CoT $(\mathbf{z},\mathbf{y})$. The per-token distribution of the student's prediction is given by $P_{\theta'}((\mathbf{z}, \mathbf{y})_t \mid \mathbf{X}, (\mathbf{z}, \mathbf{y})_{<t})$.

Without introducing an external large teacher model, the teacher model $\pi_{\theta}$ should be equipped with high-quality CoT as the privileged reference. However, verified RCA-specific rationale CoT is unavailable for this purpose. To address this without introducing extra resources, we reuse the rationalization input $\mathbf{X^{\star}}$ and reasoning response $\mathbf{r^{\star}}$ explored in the previous stage as \textbf{auxiliary RCA evidence} for the teacher. The previous reasoning $\mathbf{r^{\star}}$ provides a full exploration of the correlation between the telemetry data and the true root cause labels, which can be used by the teacher model to provide more faithful and adaptive token-level supervision to the student model. Though self-rectification by $\pi_{\theta'}$ itself is also applicable as in On-Policy Self-Distillation (OPSD)~\cite{opsd}, we found $\pi_{\theta'}$ is biased towards the rationale CoT sampled on-policy, even when provided with $\mathbf{X^{\star}}$ and $\mathbf{r^{\star}}$ (see Table~\ref{tab:ablation}). We thus employ $\pi_{\theta}$ as the teacher model. The teacher's token-wise distribution is given by
$P_{\theta}((\mathbf{z}, \mathbf{y})_t \mid \mathbf{X^{\star}}, \mathbf{r^{\star}}, (\mathbf{z}, \mathbf{y})_{<t})$.
By minimizing the JS divergence loss
\begin{equation}
  \begin{split}
    \mathcal{L}_{js} &= \sum_{t=1}^{T} D_{JS} \bigg( P_{\theta'}((\mathbf{z}, \mathbf{y})_t \mid \mathbf{X}, (\mathbf{z}, \mathbf{y})_{<t}) \\
    &\qquad \parallel P_{\theta}((\mathbf{z}, \mathbf{y})_t \mid \mathbf{X^{\star}}, \mathbf{r^{\star}}, (\mathbf{z}, \mathbf{y})_{<t}) \bigg),
  \end{split}
\end{equation}
the teacher $\pi_{\theta}$ performs adaptive and faithful token-level rectification to correct the student's rationale CoT generation. This self-rectification mechanism thus enables the student model $\pi_{\theta'}$ to refine its reasoning capabilities for RCA without requiring external supervision or additional resources.

\section{Experiments}

\begin{table}[!t]
  \small
  \setlength{\tabcolsep}{2pt}
  \centering
  \caption{Dataset statistics after data formalization. We measure the average sample length by the number of tokens of the encoded concatenation of the telemetry data, using the Qwen3.5-9B~\cite{qwen3.5} tokenizer.}
  \label{tab:dataset_statistics}
  \begin{tabular}{@{} l c c c c @{}}
    \toprule
    \textbf{Dataset} & \makecell{\textbf{\# Faults}} & \makecell{\textbf{Root Cause} \\ \textbf{Types}} & \makecell{\textbf{Formalized} \\ \textbf{Samples}} & \makecell{\textbf{Avg. Sample} \\ \textbf{Length}} \\
    \midrule
    NeZha     & 101 & 4 & 1869 & 7.9k \\
    AIOps2022 & 204 & 11 & 2934 & 6.2k \\
    DeepHunt  & 160 & 11 & 2393 & 6.3k \\
    AIOps2025 & 170 & 7 & 1688 & 4.7k \\
    \bottomrule
  \end{tabular}
\end{table}

\begin{table*}[!t]
  \small
  \centering
  \setlength{\tabcolsep}{4pt}

  \caption{
    Main RCA results (\%). L\_Acc, T\_Acc, and T\_F1 denote root-cause localization accuracy, cause-type accuracy, and cause-type macro-F1, respectively, with higher values indicating better performance. Best result per column is boldfaced.
  }
  \label{tab:main_results}

  \begin{tabular}{ccccccccccccc}
    \toprule
    \multirow{2}{*}{\textbf{Method}}
    &
    \multicolumn{3}{c}{\textbf{NeZha}}
    &
    \multicolumn{3}{c}{\textbf{AIOps2022}}
    &
    \multicolumn{3}{c}{\textbf{DeepHunt}}
    &
    \multicolumn{3}{c}{\textbf{AIOps2025}}
    \\

    \cmidrule(lr){2-13}

    &
    \textbf{L\_Acc}
    &
    \textbf{T\_Acc}
    &
    \textbf{T\_F1}
    &
    \textbf{L\_Acc}
    &
    \textbf{T\_Acc}
    &
    \textbf{T\_F1}
    &
    \textbf{L\_Acc}
    &
    \textbf{T\_Acc}
    &
    \textbf{T\_F1}
    &
    \textbf{L\_Acc}
    &
    \textbf{T\_Acc}
    &
    \textbf{T\_F1}
    \\

    \midrule
    \multicolumn{13}{l}{\textbf{Conventional RCA Models}} \\
    CausalRCA  & 23.29 & -- & -- & 55.58 & -- & -- & 43.27 & -- & -- & 63.43 & -- & -- \\
    LagRCA
    & 33.28 & -- & -- & 63.94 & -- & -- & 59.97 & -- & -- & 58.29 & -- & -- \\
    NeZha  & 72.36 & 71.48 & 52.50 & 32.97 & 25.10 & 13.76 & 20.61 & 29.47 & 16.12 & 26.47 & 29.14 & 27.03 \\
    \midrule
    \multicolumn{13}{l}{\textbf{Open-Source LLMs}} \\
    Qwen3-30B-A3B-Instruct
    &47.74 & 45.82& 43.00&55.02 &26.34 &23.54 &58.79 &27.44 &22.87 &46.83 &41.14 &36.20 \\
    Ministral-3-14B-Instruct
    &35.04 &34.12 &34.56 &55.73 &32.23 &26.95 &53.55 &31.89 &25.49 & 39.97&32.79 & 31.07\\

    Ministral3-8B-Instruct
    & 27.28& 32.37& 30.97&46.18 &24.96 &22.00 &45.79 &25.81 & 21.73&32.12 &32.91 & 28.02 \\

    \midrule
    Qwen3.5-35B-A3B
    & 72.05& 73.86& 71.96&58.27 &36.92 &28.31 &69.55 &42.62 &35.04 &44.64 &49.25 &44.71 \\
    Qwen3.5-9B
    &59.89 & 55.62& 56.11&56.86 & 31.86& 25.74& 72.16& 41.09& 32.84&45.74 & 48.98& 42.41\\
    Ministral3-14B-Reasoning
    & 52.21& 51.43& 43.73& 53.17& 30.84& 26.85 &58.31 &34.95 &29.51 & 50.16& 48.77& 41.67\\
    Ministral3-8B-Reasoning
    & 46.05& 54.59&41.25 &50.88 &27.31 &22.32  &45.79 &25.81 &21.73 &36.52 &37.41 &32.96 \\
    GLM-4.7-Flash
    &58.96 &55.32 &54.30 &59.02 &35.24 &31.49 &67.40 &42.45 &35.74 &50.30 &52.81 & 49.17\\

    \midrule
    \multicolumn{13}{l}{\textbf{RCA-Specific LLMs}} \\
    RCA-Agent
    & 53.82 & 52.26 & 47.29 & 33.89& 23.63&17.20 & 42.61 & 23.41 & 17.20 & 30.00 & 27.65 & 23.40\\
    FoundRoot-14B
    & 47.41& 54.22&44.20 & 49.82&26.13 &20.00 & 50.18& 21.88& 17.69& 38.10& 38.10& 33.34\\
    RootReasoner (Ours)
    &\textbf{89.23} & \textbf{86.16}& \textbf{81.50}
    & \textbf{86.24}& \textbf{75.15}& \textbf{66.61}
    &\textbf{86.96} & \textbf{72.90} & \textbf{59.82}
    & \textbf{77.29}& \textbf{80.19}& \textbf{76.33}\\
    \bottomrule
  \end{tabular}
\end{table*}

\paragraph{Datasets.} Four public RCA datasets that contain the three telemetry sources with injected faults are used in our experiments, including \textbf{NeZha}~\cite{nezha}, \textbf{AIOps2022}\footnote{https://competition.aiops.cn/\label{fn:aiops}}, \textbf{DeepHunt}~\cite{deephunt}, and \textbf{AIOps2025}\footref{fn:aiops}.
Note that due to the high cost of collecting fault data and the risk of exposing sensitive information, there are no publicly available multi-source RCA datasets with real faults.
By applying the data formalization process, we establish four RCA datasets at the request-level for LLM-based analysis. The statistics of the resulting datasets are summarized in Table~\ref{tab:dataset_statistics}. Each dataset is split into train and test sets without overlapping fault injections, ensuring that the LLM is evaluated on unseen fault instances.
A more detailed process of data formalization is presented in Appendix \ref{app:experimental_details}.

\paragraph{Baselines and Evaluation Metrics.}
We evaluate RootReasoner against various recent open-source RCA models, grouped in three categories: (1) \textbf{Conventional RCA models}: CausalRCA~\cite{causalrca}, NeZha~\cite{nezha}, and LagRCA~\cite{lagrca}; (2) \textbf{Open-source LLMs}: Qwen3-30B-A3B-Instruct~\cite{qwen3}, Qwen3.5-35B-A3B, Qwen3.5-9B~\cite{qwen3.5}, Ministral-3-14B-Instruct, Ministral-3-8B-Instruct, Ministral3-14B-Reasoning, Ministral3-8B-Reasoning~\cite{ministral3}, and GLM-4.7-Flash~\cite{glm}; (3) \textbf{RCA-Specific LLMs}: RCA-Agent~\cite{openrca} and FoundRoot-14B~\cite{foundroot}.
To comprehensively evaluate the performance on the RCA task, we establish three deterministic metrics, namely root cause type accuracy $\textbf{T\_Acc}$, root cause location accuracy $\textbf{L\_Acc}$, and Macro-F1 for root cause type $\textbf{T\_F1}$. The details of the metric definitions are given in Appendix \ref{app:experimental_details}.

\paragraph{Implementation Details.}
For conventional RCA models and RCA-Agent, we make only necessary modifications to adapt them to the request-level RCA task while keeping their original core configurations. For open-source LLMs and FoundRoot-14B, we follow their recommended inference settings for evaluation.
For RootReasoner, we employ Qwen3.5-9B~\cite{qwen3.5} as the base model and apply LoRA fine-tuning~\cite{lora} for both learning stages.
All experiments are conducted using RTX PRO 6000 GPUs. More details of RootReasoner and the compared methods are provided in Appendix \ref{app:experimental_details}.

\subsection{Main Results}
Table~\ref{tab:main_results} presents the RCA performance across four evaluation datasets.
RootReasoner establishes pronounced superiority over all competing methods
across all datasets and evaluation metrics. In particular,
despite being built upon compact 8B/9B base LLMs, RootReasoner markedly surpasses the much larger reasoning models Qwen3.5-35B-A3B and GLM-4.7-Flash, achieving average gains of 24.9\%, 30.0\%, and 27.2\% in L\_Acc, T\_Acc, and T\_F1, respectively. These results provide compelling evidence that model scaling and general-purpose reasoning alone are insufficient for multi-source RCA. Instead, task-specific self-evolution equips compact LLMs with markedly stronger evidence-grounded diagnostic reasoning. RootReasoner also surpasses RCA-agent, indicating that iterative action-reflection workflows cannot compensate for inadequate intrinsic reasoning over complex fault diagnosis. By combining RCA-specific rationale CoT and fine-grained optimization, RootReasoner can effectively mitigate this issue, offering much more reliable RCA reasoning.

\subsection{Model Analysis}

\paragraph{Ablation Study.}

\begin{table}
  \centering
  \small
  \caption{Ablation study of model components.}
  \label{tab:ablation}
  \setlength{\tabcolsep}{2pt}
  \begin{tabular*}{\columnwidth}{@{\extracolsep{\fill}}lc*{6}{c}@{}}
    \toprule
    \textbf{Rationale} & \textbf{Self-} &
    \multicolumn{3}{c}{\textbf{NeZha}} &
    \multicolumn{3}{c@{}}{\textbf{AIOps2022}} \\
    \cmidrule(lr){3-5} \cmidrule(l){6-8}
    \textbf{CoT SFT} & \textbf{Rect.}
    & \textbf{L\_Acc} & \textbf{T\_Acc} & \textbf{T\_F1}
    & \textbf{L\_Acc} & \textbf{T\_Acc} & \textbf{T\_F1} \\
    \midrule
    -- & --
    & 59.89 & 55.62 & 56.11 & 56.86 & 31.86 & 25.74 \\
    Free-form & -- & 84.18 & 77.02 & 69.89 & 80.69 & 66.23 & 58.19 \\
    RCA-specific & -- & 85.74 & 82.66 & 76.82 & 83.88 & 67.38 & 59.42 \\
    RCA-specific & OPSD & 87.79 & 83.13 & 78.56 & 83.30 & 64.55 & 56.11 \\
    Free-form & $\pi_{\theta}$ & 84.82 & 79.12 & 71.92 & 83.21 & 69.70 & 61.66 \\
    RCA-specific & $\pi_{\theta}$
    & \textbf{89.23} & \textbf{86.16} & \textbf{81.50}
    & \textbf{86.24} & \textbf{75.15} & \textbf{66.61} \\
    \bottomrule
  \end{tabular*}
\end{table}

To verify the design of RootReasoner, we conduct a series of ablation studies on NeZha and AIOps2022, each targeting a key component. As shown in Table~\ref{tab:ablation}, adding either the proposed rational CoT or self-rectification module significantly improves over the base model Qwen3.5-9B. For the rationale CoT component, replacing the proposed RCA-specific CoT with free-form CoT, which is generated by rationalization without imposing any specific structure, leads to consistent performance degradation on both datasets: L\_Acc, T\_Acc, and T\_F1 decrease by 2.81\%, 4.26\%, and 5.54\% on average, respectively. The degradation stems from its unstructured nature, which weakens the progressive integration of heterogeneous telemetry and obscures fault-propagation paths. Moreover, the limited accuracy of the base model suggests that employing rejection sampling to create SFT data can be ineffective. We also present an evaluation of the efficiency of rejection sampling in Appendix \ref{app:additional_results}.
Furthermore, we evaluate the teacher selection in the self-rectification of token-level distribution.
Since the student reasoning is rectified by the teacher's per-token distribution, the reliability of the teacher's distribution is crucial for effective rectification. As an alternative to our approach, we evaluate the effect of OPSD that uses the same SFT model as both teacher and student. Despite using the same privileged rationalization knowledge for both teacher models, OPSD consistently underperforms our method, as its SFT-initialized teacher inherits biases similar to those of the student and provides limited complementary supervision. Free-form CoT with $\pi_{\theta}$ as the teacher also underperforms our method.
This highlights the importance of the broader reasoning distributions preserved by the general teacher in rectifying student-generated trajectories.

\paragraph{Cross-Dataset Generalization.}
\begin{figure}[!t]
  \centering
  \includegraphics[width=\linewidth]{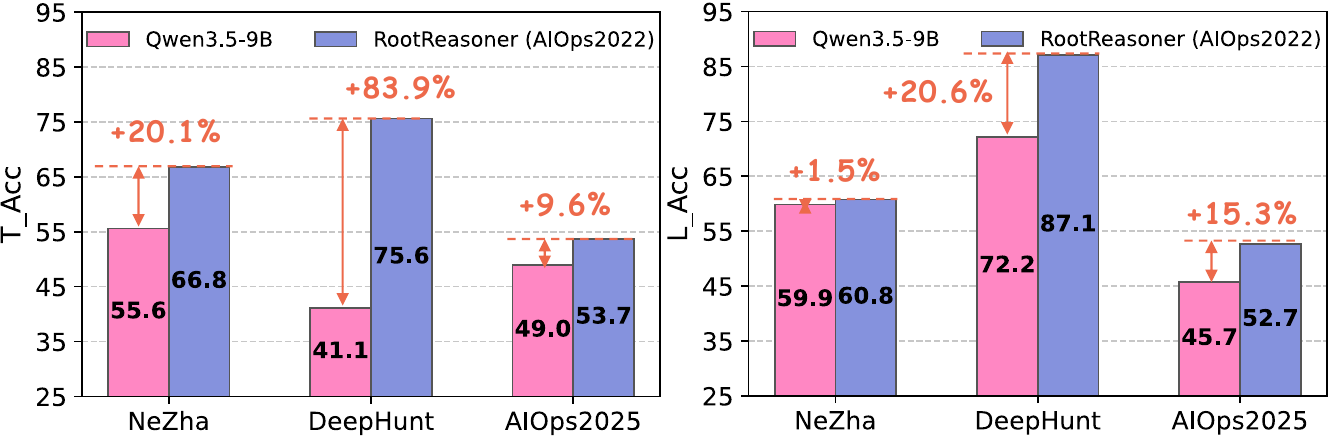}
  \caption {Zero-shot cross-dataset generalization of RootReasoner trained on AIOps2022.}
  \label{fig:cross_dataset}
\end{figure}
Figure~\ref{fig:cross_dataset} reports the zero-shot cross-dataset results of RootReasoner trained only on AIOps2022 and directly evaluated on three unseen datasets. RootReasoner consistently outperforms vanilla Qwen3.5-9B across all three datasets, showing strong transferability beyond the source domain. The gains are most pronounced on DeepHunt, where RootReasoner improves T\_Acc and L\_Acc by 83.9\% and 20.6\%, respectively. This substantial improvement benefits from the shared root-cause label set and similar microservice architecture between DeepHunt and AIOps2022, which facilitates effective transfer of diagnostic knowledge.
Remarkably, RootReasoner also generalizes well to NeZha and AIOps2025 despite their partially non-overlapping root-cause labels and different system architectures. Compared with Qwen3.5-9B, it yields average improvements of 14.9\% and 8.4\% in T\_Acc and L\_Acc across these two datasets, respectively. These results indicate that RootReasoner learns reusable diagnostic reasoning patterns rather than dataset-specific label mappings. During transfer, lightweight target-specific priors, \eg, exception and unexpected-return in NeZha, are sufficient to adapt these patterns to previously unseen root causes. This suggests that the model has internalized a transferable diagnostic knowledge base that supports robust RCA across different telemetry distributions and system architectures under prior guidance.

\begin{figure}[!t]
  \centering
  \includegraphics[width=\linewidth]{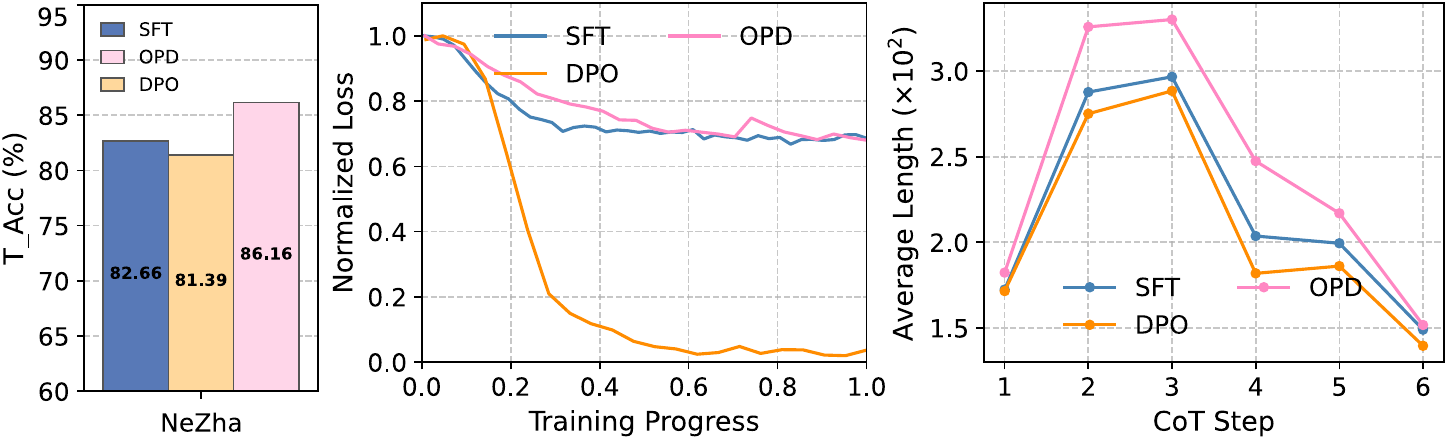}
  \caption {DPO- vs OPD-based self-rectification on NeZha.}
  \label{fig:opt}
\end{figure}

\paragraph{Exploration of Self-Rectification.}
The OPD-based self-rectification in RootReasoner performs a token-level distribution optimization to rectify the CoT generation of the SFT model. To understand the advantages of this approach, we compare it with a sequence-level rectification mechanism based on Direct Preference Optimization (DPO)~\cite{dpo}. Under the self-rectification setting, we employ $\pi_{\theta}$ with privileged knowledge of the ground truth to correct the reasoning step, forming preference pairs for rectification with DPO~\cite{logreasoner,chen2026orapo}. The experiments are conducted on NeZha and AIOps2022. We show the results on NeZha in~Figure~\ref{fig:opt} and present the rest in Appendix \ref{app:additional_results}. Figure~\ref{fig:opt} shows the DPO-based model decays on RCA accuracy, while the OPD-based one consistently improves the performance. To understand the underlying reasons, we further compare the training loss curves and the step-wise length of rationale CoT generated on test samples in~Figure~\ref{fig:opt}. We observe that DPO loss quickly reaches a very low plateau, while the SFT loss and OPD loss converge more steadily to their proper minima. Moreover, the model rectified with DPO mostly preserves the CoT step length of the original SFT model, while the model rectified with OPD can adaptively extend the reasoning length of key steps. This suggests that the DPO-rectified model tends to overfit to the format of the RCA training data, while the OPD-rectified model captures the RCA reasoning rationale learned in the previous stage and adaptively refines the reasoning structure where necessary.

\begin{figure}[!t]
  \centering
  \includegraphics[width=\linewidth]{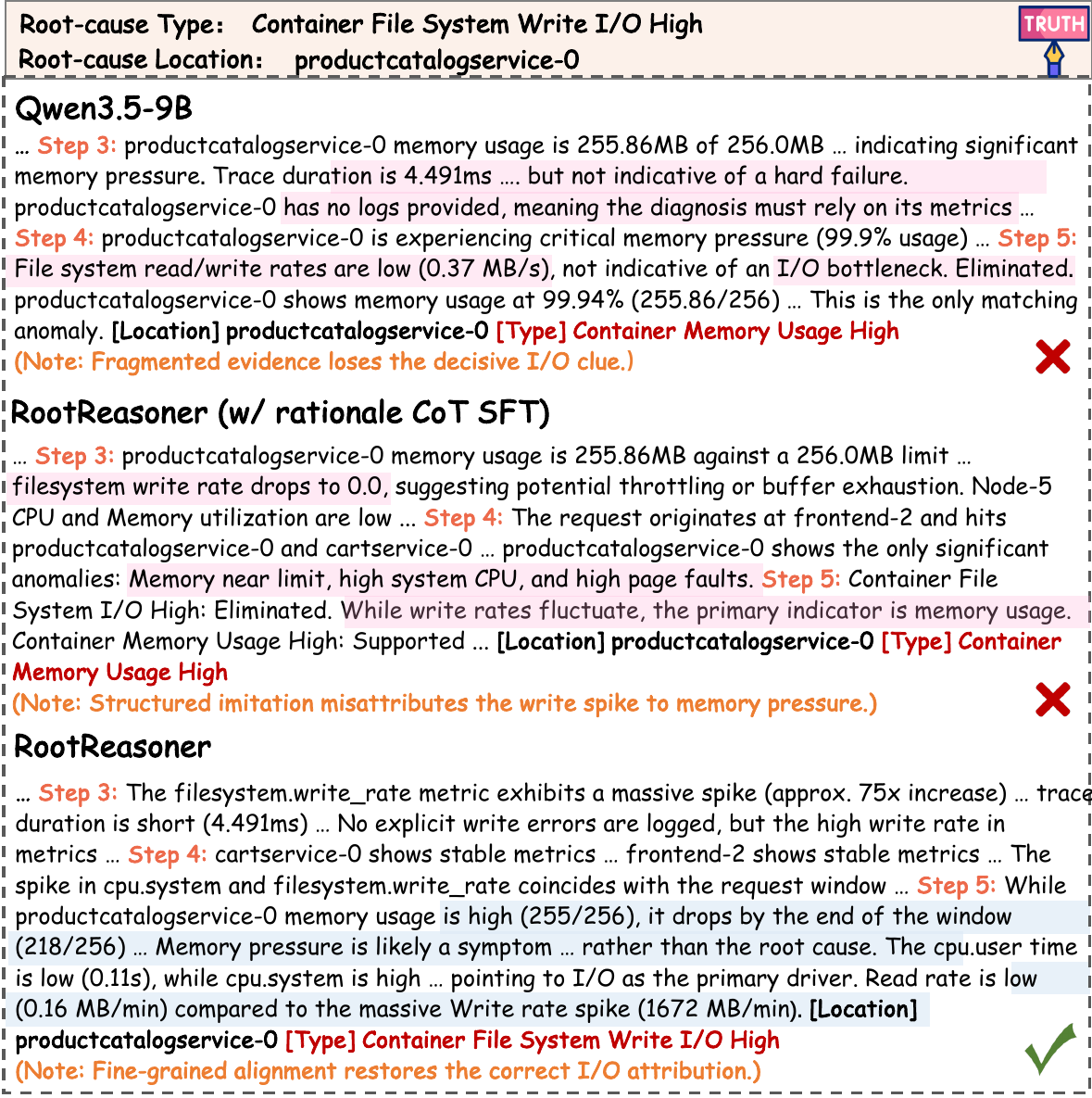}
  \caption{A case study for the base model and RootReasoner.}
  \label{fig:case}
\end{figure}

\paragraph{Analysis of Rectified Reasoning.}
We perform a qualitative analysis of how the two stages of RootReasoner progressively improve RCA reasoning.  Figure~\ref{fig:case} compares the base model (Qwen3.5-9B), RootReasoner w/ rationale CoT SFT only, and the full RootReasoner on an AIOps2022 case with the Container File System Write I/O High fault at productcatalogservice-0. The base model fails to reconcile normal trace and log observations with competing memory and filesystem evidence, causing the decisive I/O clue to be lost and the correct cause to be prematurely eliminated. With rationale CoT SFT, it better organizes cross-source evidence through structured RCA reasoning, but remains constrained by rationale imitation and misattributes the write-rate spike to memory pressure. The full RootReasoner can effectively identify the 75$\times$ write-rate increase, link elevated cpu.system to I/O activity, and distinguish transient memory pressure from the primary cause. This comparison shows that the RCA-prior-guided rationale CoT improves heterogeneous telemetry integration, while the proposed self-rectification corrects fine-grained attribution errors over long-horizon reasoning trajectories. We also analyze some typical failure cases, which can be found in Appendix \ref{app:additional_results}.

\section{Conclusion}

In this work, we propose \textbf{RootReasoner}, a self-rectified framework for reliable root cause analysis over heterogeneous telemetry.
RootReasoner leverages two key designs: an RCA-specific rationale CoT schema for decomposing the reasoning over long-horizon, heterogeneous telemetry into a sequence of progressive, system-transferable stages for RCA, and an auxiliary-evidence-grounded self-rectification for directly optimizing token-level distributions throughout the generated reasoning trajectory. Experiments on four RCA benchmarks demonstrate consistent improvements over conventional RCA methods, general-purpose LLMs, and RCA-specific LLMs.
This work establishes a foundation for future advances in cross-system RCA-specific pre-training over multi-source telemetry, which will substantially strengthen generalization across diverse microservice architectures.

\section*{Acknowledgments}
This research is supported by the National Research Foundation, Singapore and CyberSG R\&D Programme Office under its Translation and Innovation Grants (CRPO-GC4-SMU-001). Any opinions, findings and conclusions or recommendations expressed in this material are those of the author(s) and do not reflect the views of the National Research Foundation and CyberSG R\&D Programme Office.

\bibliography{aaai2027}

\appendix
\setcounter{table}{0}
\setcounter{figure}{0}
\renewcommand{\thetable}{\Roman{table}}
\renewcommand{\thefigure}{\Roman{figure}}
\setcounter{secnumdepth}{1}
\section*{\LARGE Appendix}

\section{Experimental Details}
\label{app:experimental_details}

\subsection{Data Formalization}

Given that microservices are highly parallel and distributed, the raw telemetry data is often massively intermixed between different operations and components. To prompt an LLM to perform RCA from the telemetry data, while it is straightforward to slice the data by fixed time intervals, the resulting samples largely contain mixed information from different requests and services, which rapidly consumes the LLM's context window and makes it difficult to reason about the root cause of a specific anomaly. To transform the raw data in a way that better facilitates the LLM's capability, we draw inspiration from~\cite{nezha} and formalize the telemetry data into a highly compact and inter-correlated structure at the request level. Taking one trace record as the anchor and associating the corresponding log and metric data with it, we obtain data samples that collect the multi-source telemetry data in the unit of a single request. This filters duplicate and irrelevant information from other requests while covering all the system components involved in the request execution, providing a more focused and comprehensive view for an LLM to reason about the root cause. After this conversion, we combine LLM and manual verification to filter false positive samples that do not convincingly correlate to the ground truth root cause labels, and deduplicate the samples to avoid biasing the LLM towards frequently occurring patterns. The resulting data samples are then split into training and testing sets without overlapping fault periods, ensuring that the LLM is evaluated on unseen fault scenarios.

Specifically, we perform the following preprocessing steps for each dataset:
\paragraph{Step 1. Definition Unification.} The raw datasets have different terminologies for the same concept of root cause types and exhibit some ambiguity in the level of granularity for root cause types (container-level or node-level). For this, we manually examine the root cause types in each dataset and unify them into consistent terminology and definition. Note that we also exclude some root cause types that are too ambiguous or unclear to be reasonably identified. These definitions are used as the general \textbf{SYSTEM\_PRIOR} in the prompt throughout the paper.

\paragraph{Step 2. Multi-Source Data Association.} Since the raw datasets, \textit{e.g.}, NeZha~\cite{nezha}, AIOps2022, DeepHunt~\cite{deephunt}, and AIOps2025, are collected by manual fault injections, the annotations are fault injection events recording the injected fault type, the affected component, and the fault injection time. Moreover, NeZha and AIOps2025 also record the fault duration. As AIOps2022 and DeepHunt do not provide the fault duration, we assume a default fault duration of $3$ minutes for the fault injection events in these two datasets for processing. For each fault injection event, we base the fault time window on the fault injection time and the fault duration to extract the corresponding traces, logs, and metrics.

Afterwards, we group the traces by trace ID and filter out traces that do not contain any spans related to the injected fault component. For each remaining trace, we associate the corresponding log and metric according to the involved components and the request processing time recorded in the trace. As the metrics are independently collected at a fixed time interval, we allow a time window of $60$ seconds before and after the request processing time to associate the metrics with the traces and logs.

\paragraph{Step 3. Token Compression.} The request-level samples obtained from the previous step still contain a large portion of redundant information that consumes the LLM's context window, such as long encoding of trace and span IDs and raw data recorded in log messages. To further reduce the token length of the samples, we perform token compression on the request-level samples. Specifically, we remap the raw trace and span IDs to compact $4$-character IDs. For log messages, we manually check the message format and identify the messages that contain redundant information. We then mask the redundant information in the log messages with a placeholder `*', while preserving the critical information that is relevant to the injected fault. For metrics, we identify those metrics that never change during the system operation time and remove them from the samples.

It is worth noting that, while dealing with the multi-source telemetry data, traces, logs, and metrics, we also note that the KPI (Key Performance Indicator) data is collected in the same way as Metrics, measuring the performance of the services, \textit{e.g.}, response time, throughput, and error rate. Though KPI data can be powerful for identifying anomaly services, it is less indicative for discovering the root cause of the anomaly, as it is often a consequence of the underlying issue rather than the cause itself. Therefore, we omit the KPI data when processing the metrics.

\paragraph{Step 4. False Positive Filtering.} After the previous two steps, we obtain a set of request-level samples that contain multi-source telemetry data related to the injected fault. However, some of these samples may not convincingly correlate to the ground truth root cause labels, which can mislead the LLM during training and evaluation. To filter out these false positive samples, we first prompt an LLM (FP8 quantized Qwen3.5-122B-A10B~\cite{qwen3.5} in our practice) to evaluate the correlation between the given sample and the ground truth root cause labels. The LLM is prompted to provide a confidence level (high, medium, or low) for the correlation between the sample and the two ground truth labels, respectively. We then directly remove samples that are evaluated as low confidence for either of the two labels. Manual verification is then performed on the remaining samples to further filter out those that are not convincingly correlated to the ground truth labels. Appendix~\ref{app:prompt_template} provides the evaluation prompt.

\paragraph{Step 5. Split and Deduplication.} To create a training set and a testing set, we split the remaining samples into two sets according to the fault injection events. Specifically, we approximately select $50\%$ of the fault injection events for training and the remaining $50\%$ for testing. All samples related to the same fault injection event are assigned to the same set, ensuring that the training and testing sets do not overlap in terms of fault scenarios.

After the splitting, we obtain two sets of request-level samples that are convincingly correlated to the ground truth root cause labels. We then deduplicate the samples to avoid biasing the LLM towards frequently occurring patterns. The definition of duplicate samples is that they have the same root cause type and location, and their traces share the same topology structure and the same operation names. To identify duplicated traces, we define a canonical trace signature for each trace, which is a string representation of the trace topology structure and the operation names. The canonical trace signature is generated by traversing the trace topology tree in a depth-first manner, and concatenating the operation names of the spans in the order they are visited. The detailed algorithm for generating the canonical trace signature is provided in Algorithm~\ref{alg:trace-signature}. With the canonical trace signature, we identified and removed the duplicated samples from both the training and testing sets, keeping at most $4$ samples for each unique combination of root cause type, location, and canonical trace signature in the training set, and at most $3$ sample for each unique combination in the testing set. After this step, we obtain the final training and testing sets for each dataset. As a result, we obtain $1,096$ training samples and $773$ testing samples for NeZha, $1,618$ training samples and $1,316$ testing samples for AIOps2022, $1,419$ training samples and $974$ testing samples for DeepHunt, and $1,008$ training samples and $680$ testing samples for AIOps2025.

\begin{algorithm}[!ht]
  \caption{Canonical Trace-Signature Generation}
  \label{alg:trace-signature}
  \begin{algorithmic}[1]
    \Require A trace record $T$
    \Ensure A canonical signature

    \State $L \gets$ span records of $T$

    \State $S \gets \emptyset$ \Comment{span identifier $\mapsto$ (start time, operation)}
    \State $C \gets \emptyset$ \Comment{parent identifier $\mapsto$ child span identifiers}

    \ForAll{$\ell \in L$}
    \State $(t, id, parent, op)\gets \ell$ \Comment{start time $t$, span identifier $id$, parent span identifier $parent$, operation name $op$}
    \State $S[id] \gets (t, op)$
    \State Append $id$ to $C[parent]$
    \EndFor

    \State $R \gets \emptyset$
    \ForAll{$parent \in \mathrm{keys}(C)$}
    \If{$parent \notin \mathrm{keys}(S)$}
    \State Append all elements of $C[parent]$ to $R$
    \EndIf
    \EndFor
    \State Sort $R$ by ascending start time in $S$

    \Function{BuildTree}{$id, path$}

    \State $(t, op) \gets S[id]$
    \If{$C[id]$ is empty or undefined}
    \State \Return $op$
    \EndIf

    \State Add $id$ to $path$
    \State Sort $C[id]$ by ascending start time in $S$
    \State $childStrings \gets [\ ]$

    \ForAll{$child \in C[id]$}
    \State $childSignature \gets \Call{BuildTree}{child, path}$
    \If{$childSignature = \texttt{invalid}$}
    \State \Return \texttt{invalid}
    \EndIf
    \State Append $childSignature$ to $childStrings$
    \EndFor

    \State Remove $id$ from $path$
    \State \Return $op \mathbin{+} \texttt{"("} \mathbin{+}$
    $\mathrm{Join}(childStrings, \texttt{", "}) \mathbin{+} \texttt{")"}$
    \EndFunction

    \State $signatures \gets [\ ]$
    \ForAll{$r \in R$}
    \State $signature \gets \Call{BuildTree}{r, \emptyset}$
    \State Append $signature$ to $signatures$
    \EndFor
    \State \Return $\mathrm{Join}(signatures, \texttt{" | "})$

  \end{algorithmic}
\end{algorithm}

\subsection{Implementation Details}

\textbf{LagRCA}~\cite{lagrca} is adapted as a metric- and trace-based root-cause localization baseline. Metrics are organized into a timestamp-by-entity--metric matrix, from which 18 consecutive one-minute observations centered on each request are extracted. These observations form five overlapping six-step windows and four one-step forecasts. Per-metric prediction errors are averaged across the forecasts to obtain case-level anomaly scores. Trace-derived service dependencies are aggregated into a static topology. Following the official training and inference pipeline, LagRCA is trained only on normal telemetry, with logs excluded. As it supports localization only, we report root-cause locations without introducing a fault-type classifier.

\textbf{CausalRCA}~\cite{causalrca} is adapted as a metric-based, instance-level root-cause localization baseline. We use the same normal telemetry and 18-observation failure cases as for LagRCA~\cite{lagrca}. Metrics from each instance are aggregated into instance-level time series, from which a shared causal graph is learned following the official procedure. Root-cause instances are ranked using PageRank, and only locations are reported.

\textbf{NeZha}~\cite{nezha} is adapted as a multimodal root-cause diagnosis baseline. We use the same failure cases and timestamps as for LagRCA~\cite{lagrca}. For each data partition, a fault-free minute is selected as the normal reference, and the corresponding metrics, traces, and logs are converted into NeZha-compatible inputs. Event-graph construction and pattern ranking follow the official pipeline. Ranked outputs are mapped to the unified location and cause labels. For node-level faults absent from NeZha's original pod/span event graphs, metric evidence is additionally incorporated.

\textbf{RCA-Agent}~\cite{openrca} is adapted as a training-free Controller--Executor baseline. Ground-truth fault types and root-cause locations are withheld from both agents, which receive only telemetry schemas and dataset-specific candidate label spaces. For each request, the Controller iteratively plans telemetry analyses, while the Executor generates and runs Python code in a stateful environment. Following the official configuration, we allow up to 25 Controller iterations, a 600-second wall-clock timeout, temperature 0, and two execution attempts per instruction. To align with ReasonRCA, the final response is restricted to one root-cause component and one dataset-specific fault type. It is evaluated using the same metrics. For reliable evaluation, each code execution is limited to 30 seconds, and requests are processed by 12 independent workers. Timed-out or invalid requests are counted as incorrect.

For all \textbf{open-source LLM} baselines~\cite{qwen3,ministral3,qwen3.5,glm}, as well as \textbf{FoundRoot}~\cite{foundroot}, we directly evaluate the official checkpoints under a unified zero-shot prompting and decoding configuration, without any task-specific fine-tuning. The reasoning models are tested with deep thinking enabled to maximize their reasoning capabilities.

\begin{table}
  \centering
  \begin{tabular}{@{}lcc@{}}
    \toprule
    \textbf{Parameter} & \textbf{Stage} \textcolor{DarkRed}{\ding{172}}  & \textbf{Stage} \textcolor{DarkRed}{\ding{173}}  \\
    \midrule
    Learning Rate & 1e-4 & 2e-5 \\
    Warmup Ratio & 0.15 & 0.1 \\
    Effective Batch Size & \multicolumn{2}{c}{16} \\
    Optimizer & \multicolumn{2}{c}{AdamW} \\
    LR Scheduler & \multicolumn{2}{c}{Cosine} \\
    \midrule
    LoRA Rank & \multicolumn{2}{c}{8} \\
    LoRA Alpha & \multicolumn{2}{c}{16} \\
    \multirow{2}{*}{LoRA Target Modules} & \multicolumn{2}{c}{q\_proj, k\_proj, v\_proj, o\_proj,} \\
    & \multicolumn{2}{c}{gate\_proj, down\_proj, up\_proj} \\
    \midrule
    Max Completion Length & \multicolumn{2}{c}{16384} \\
    Temperature & \multicolumn{2}{c}{0.6} \\
    Top-p & \multicolumn{2}{c}{0.95} \\
    Top-k & \multicolumn{2}{c}{20} \\
    \bottomrule
  \end{tabular}
  \caption{Training and inference hyperparameter configuration of RootReasoner.}
  \label{tab:impl}
\end{table}

For the training of \textbf{RootReasoner}, we employ the hyperparameter configurations in~Table~\ref{tab:impl}. We also constrain the JS divergence loss $\mathcal{L}_{js}$ in Stage 2 to the $top$-$50$ vocabulary~\cite{rethink_opd} to reduce the memory cost. The sampling hyperparameters for inference are also presented in~Table~\ref{tab:impl}, which are the recommended settings from~\cite{qwen3.5}. The maximum completion length is set to $16,384$ tokens, which is sufficient for the LLM to generate a complete RCA rationale. Since the RCA-specific rationale CoT are generated without paired deep thinking, we disable deep thinking during fine-tuning and inference of RootReasoner.

\subsection{Definitions of Evaluation Metrics}

Let $N$ denote the number of test samples. For the $i$-th request, $y_{\mathrm{rct}}^{(i)}$ and $y_{\mathrm{rcl}}^{(i)}$ denote the ground-truth root-cause type and location, while $\hat{y}_{\mathrm{rct}}^{(i)}$ and $\hat{y}_{\mathrm{rcl}}^{(i)}$ denote the corresponding predictions. Our metrics are defined as follows.

\paragraph{Root-Cause Type Accuracy.}
Root-cause type accuracy measures the proportion of samples for which the root-cause type is correctly identified:

\begin{equation}
\mathrm{T\_Acc}=\frac{1}{N}\sum_{i=1}^{N}\mathbb{I}\left(\hat{y}_{\mathrm{rct}}^{(i)}=y_{\mathrm{rct}}^{(i)}\right).
\end{equation}

\paragraph{Root-Cause Location Accuracy.}
Root-cause location accuracy measures the proportion of samples for which
the failure-originating component is correctly localized:

\begin{equation}
\mathrm{L\_Acc}=\frac{1}{N}\sum_{i=1}^{N}\mathbb{I}\left(\hat{y}_{\mathrm{rcl}}^{(i)}=y_{\mathrm{rcl}}^{(i)}\right).
\end{equation}

\paragraph{Macro-F1 for Root-Cause Type.}
Let $\mathcal{C}$ denote the set of root-cause types. The macro-F1 score is computed as the unweighted average of the class-wise F1 scores:

\begin{equation}
\mathrm{T\_F1}=\frac{1}{|\mathcal{C}|}\sum_{c \in \mathcal{C}}\frac{2\,\mathrm{Precision}_{c}\mathrm{Recall}_{c}}{\mathrm{Precision}_{c}+\mathrm{Recall}_{c}}.
\end{equation}

\paragraph{Reason Score.}
Reason Score evaluates the quality of the generated RCA rationale using an
LLM-based judge. The judge assesses whether the reasoning is consistent
with the observed telemetry, correctly distinguishes root causes from
propagated symptoms, and logically supports the final diagnosis, following existing evaluation methods~\cite{zheng2023mt-bench,guo2024owl}.

\onecolumn
\raggedbottom
\section{Prompts Used in Our Work}\label{app:prompt_template}

  \begin{promptbox}
    {Prompt for Filtering False Positive Samples}
    You are an expert Site Reliability Engineer (SRE) and AIOps specialist evaluating a dataset of microservice telemetry (traces, logs, and metrics).

    A human expert has already identified that a system-wide fault occurred during a broad time window. The known root cause is \{VERIFIED\_ROOT\_CAUSE\} and the origin location is \{VERIFIED\_LOCATION\}. According to the system design, we have the following known prior:

    [SYSTEM\_PRIOR] \{SYSTEM\_PRIOR\} [SYSTEM\_PRIOR]

    Your specific task is to evaluate a single request processed during this window and act as a STRICT JUDGE. You must determine if this specific request's telemetry contains sufficient, high-quality evidence to independently infer the known root cause and location.

    Your objective is to filter out noise. Only retain data that provides a definitive match or serves as a highly suggestive "hard sample."

    \#\#\# Step-by-Step Analysis Instructions:

    You must strictly follow these analytical steps and document your findings before determining your final confidence levels:

    1. Contextualize the Target: Based on the SYSTEM\_PRIOR, explicitly define the theoretical telemetry signatures that would prove \{VERIFIED\_ROOT\_CAUSE\} specifically at \{VERIFIED\_LOCATION\}. Note that expected signatures may extend beyond those suggested in the prior.

    2. Independent Modality Scan: Analyze the Traces for latency/topology anomalies; the Metrics for resource saturation; and the Logs for explicit errors AS WELL AS semantic "unsuccessful" operational messages. Do not discard repeated clues; you must aggregate them. Note that log messages containing specific data have been minimally processed to mask out sensitive information with "*" symbols. Do not consider messages with masked, incomplete or empty data structures as suspicious or anomalous. Focus on the semantic meaning of the log messages.

    3. Back-propagate Findings: Microservice faults cascade. If MULTIPLE anomalies are found, traverse backward through the request's call graph (via traces) to isolate the initial origin, as the root cause is often upstream of the most obvious logged error. If only a SINGLE piece of evidence is found, you can directly identify its location as the potential origin without back-propagation.

    4. Cross-Modality Correlation: Evaluate if the root anomalies identified in Step 3 temporally align and logically prove the target defined in Step 1.

    5. Strict Evaluation: Assess the strength of this correlation against the Confidence Level criteria below.

    \#\#\# Confidence Levels (Apply independently to Cause and Location):

    * HIGH: The data contains clear, explicit, and unambiguous evidence directly identifying the cause or location (e.g., explicit stack traces, exact metric spikes at the failure timestamp).

    * MEDIUM (Hard Samples): The data contains indirect but highly suggestive evidence. A logical, defensible bridge can be drawn to the true cause/location without relying on explicit error tags.

    * LOW: The data lacks diagnostic value. This includes normal background behavior, tangential errors, or coincidental anomalies that do not reasonably point to this specific fault. If the connection requires speculation, classify it as LOW.

    \#\#\# Telemetry Data for the Request:

    [TRACES] \{\{TRACE\_DATA\}\} [/TRACES]

    [LOGS] \{\{LOG\_DATA\}\} [/LOGS]

    [METRICS] \{\{METRIC\_DATA\}\} [/METRICS]

    \#\#\# Output Format:

    Provide your evaluation using the exact structure below. Do not include any other text outside of these sections.

    [STEP-BY-STEP ANALYSIS]

    Step 1 (Expected Signatures): [What specific signatures are expected for this verified fault and location?]

    Step 2 (Discovered Anomalies): [What actual anomalies were found in the traces, metrics, and logs?]

    Step 3 (Topology Back-propagation): [If multiple anomalies exist, trace them backward through the call graph to find the earliest origin. If only one anomaly exists, state its location and cause directly.]

    Step 4 (Target Correlation): [How strongly does the origin point match the expected signatures from Step 1?]

    [EVIDENCE]

    [Quote the specific trace span, log line, or metric that serves as the strongest proof. If none exists, state "None."]

    [CONFIDENCE\_CAUSE]

    [Output ONLY: HIGH, MEDIUM, or LOW]

    [CONFIDENCE\_LOCATION]

    [Output ONLY: HIGH, MEDIUM, or LOW]
  \end{promptbox}

  \begin{promptbox}
    {Relationalization Prompt for RCA-Prior-Guided Rationale CoT Generation}
    You are an experienced Site Reliability Engineer and System Architect. Your specialty is forensic telemetry analysis and diagnosing complex system failures in microservice systems. You will be provided with raw telemetry data (Traces, Logs, and Metrics) correlated to a single request collected around the time of a system fault.

    A human expert has already identified that a system-wide fault occurred during a broad time window. The known root cause is \{VERIFIED\_ROOT\_CAUSE\} and the origin location is \{VERIFIED\_LOCATION\}. According to the system design, we have the following known prior:

    [SYSTEM\_PRIOR] \{SYSTEM\_PRIOR\} [/SYSTEM\_PRIOR]

    Your task is to perform a two-phase reasoning-and-formatting process to restore the analytical traces to construct high-quality training data. The analytical process should reveal the reasoning steps that infer the correct root cause and location from the telemetry data when the root cause and location are unknown.

    \#\#\# PHASE 1: Reasoning

    During your reasoning phase, prior to generating your final response, you must perform a step-by-step reverse engineering of the fault. You must execute the following sequence of steps:

    1. Contextualize the Target: Based on the SYSTEM\_PRIOR, explicitly define the theoretical telemetry signatures that would prove \{VERIFIED\_ROOT\_CAUSE\} specifically at \{VERIFIED\_LOCATION\}. For other possible root causes given by the SYSTEM\_PRIOR, define their expected telemetry signatures as well to form a comprehensive comparison. Note that expected signatures may extend beyond those suggested in the prior.

    2. Understand the Telemetry: Thoroughly understand the telemetry data and build a holistic model of the request's behavior. Map the trace call graph (noting critical paths and operational delays), summarize the sequence and status of log events, and summarize the metric change states for the involved pods.

    3. Scan for Suspicious Clues: Analyze the Traces for latency/topology anomalies; the Metrics for resource saturation; and the Logs for explicit errors AS WELL AS semantic "unsuccessful" operational messages. DO NOT limit your search to the expected signatures from Step 1. Identify any anomalies that could potentially support any root cause or location. Do not discard repeated clues; you must aggregate them. Note that log messages containing specific data have been minimally processed to mask out sensitive information with "*" symbols. Do not consider messages with masked, incomplete or empty data structures as suspicious or anomalous. Focus on the semantic meaning of the log messages.

    4. Back-propagate Findings: Microservice faults cascade. If MULTIPLE anomalies are found, traverse backward through the request's call graph (via traces) to isolate the initial origin, as the root cause is often upstream of the most obvious logged error. If only a SINGLE piece of evidence is found, you can directly identify its location as the potential origin without back-propagation.

    5. Eliminate False Positives: If multiple possible root causes or locations are identified after Step 3, evaluate each against the expected root cause and location. Eliminate any that do not logically align with the expected conclusion, and justify your reasoning for each elimination.

    \#\#\# PHASE 2: Formatting

    After completing your reasoning, you must generate a coherent and comprehensive report based on the analysis from Phase 1. This report MUST be written from the perspective of an investigator who does NOT know the answer in advance. It must read like a real-time, blind discovery.

    Output Format:

    Use the exact structure below for your formatted report. Do not include any other text outside of these sections. Do not recommend any remediation.

    [STEP-BY-STEP ANALYSIS]

    Step 1: [Your expected signatures for each possible root cause]

    Step 2: [Your holistic understanding of the telemetry data, including the trace call graph and durations, log event sequence, and metric change states for the involved pods.]

    Step 3: [ALL suspicious findings found in Traces, Logs, and Metrics]

    Step 4: [Back-propagation topology logic to find the origin. Do not write retroactively or treat the fault or location as a known, confirmed fact before your final deduction.]

    Step 5: [Elimination of false positives and justification. Do not write retroactively or treat the fault or location as a known, confirmed fact before your final deduction. NEVER say things like "Because the fault/location is X, we see Y."]

    [FINAL EVIDENCE]

    [Write a concise quote explicitly stating the exact span(s), log(s), or metric(s) that proves the root cause label and location.]

    [ROOT CAUSE LOCATION]

    [Output ONLY the specific node name or pod name where the fault originated. If the ROOT CAUSE TYPE is a Node related issue, the location should be the correlated node name. Otherwise, the location should be the correlated pod name.]

    [ROOT CAUSE TYPE]

    [Write a finalized categorical label of the root cause. Do NOT append causal chains, symptoms, or downstream effects to the label.]

    \#\#\# Telemetry Data for the Request:

    [TRACES] \{\{TRACE\_DATA\}\} [/TRACES]

    [LOGS] \{\{LOG\_DATA\}\} [/LOGS]

    [METRICS] \{\{METRIC\_DATA\}\} [/METRICS]
  \end{promptbox}

  \begin{promptbox}
    {Prompt for RCA Inference with Rationale CoT}
    You are an experienced Site Reliability Engineer and System Architect. Your specialty is forensic telemetry analysis and diagnosing complex system failures in microservice systems. You will be provided with raw telemetry data (Traces, Logs, and Metrics) correlated to a single request collected around the time of a system fault. Your task is to perform comprehensive Root Cause Analysis (RCA) on the single, failing or anomalous request based on the provided telemetry data.

    According to the system design, we have the following known prior:

    [SYSTEM\_PRIOR] \{\{SYSTEM\_PRIOR\}\} [/SYSTEM\_PRIOR]

    \#\#\# Step-by-Step Analysis Instructions:

    You must strictly follow these analytical steps and document your findings before determining your final conclusion:

    1. Contextualize the Target: Based on the SYSTEM\_PRIOR, explicitly define the theoretical telemetry signatures that would prove each possible root cause. Note that the expected signatures may extend beyond those suggested in the prior.

    2. Understand the Telemetry: Thoroughly understand the telemetry data and build a holistic model of the request's behavior. Map the trace call graph (noting critical paths and operational delays), summarize the sequence and status of log events, and summarize the metric change states for the involved pods.

    3. Scan for Suspicious Clues: Analyze the Traces for latency/topology anomalies; the Metrics for resource saturation; and the Logs for explicit errors AS WELL AS semantic "unsuccessful" operational messages. DO NOT limit your search to the expected signatures from Step 1. Identify any anomalies that could potentially support any root cause or location. Do not discard repeated clues; you must aggregate them. Note that log messages containing specific data have been minimally processed to mask out sensitive information with "*" symbols. Do not consider messages with masked, incomplete or empty data structures as suspicious or anomalous. Focus on the semantic meaning of the log messages.

    4. Back-propagate Findings: Microservice faults cascade. Microservice faults cascade. If MULTIPLE anomalies are found, traverse backward through the request's call graph (via traces) to isolate the initial origin, as the root cause is often upstream of the most obvious logged error. If only a SINGLE piece of evidence is found, you can directly identify its location as the potential origin without back-propagation.

    5. Eliminate False Positives: If multiple potential root causes or locations remain, evaluate them against each other. Eliminate false positives that lack systemic evidence and justify your final selection.

    \#\#\# Output Format:

    Use the exact structure below for your formatted report. Do not include any other text outside of these sections. Do not recommend any remediation.

    [FINAL EVIDENCE]

    [Write a concise quote explicitly stating the exact span(s), log(s), or metric(s) that proves the root cause label and location.]

    [ROOT CAUSE LOCATION]

    [Output ONLY the specific node name or pod name where the fault originated. If the ROOT CAUSE TYPE is a Node related issue, the location should be the correlated node name. Otherwise, the location should be the correlated pod name.]

    [ROOT CAUSE TYPE]

    [Write a finalized categorical label of the root cause. Do NOT append causal chains, symptoms, or downstream effects to the label.]

    \#\#\# Telemetry Data for the Request:

    [TRACES] \{\{TRACE\_DATA\}\}[/TRACES]

    [LOGS] \{\{LOG\_DATA\}\}[/LOGS]

    [METRICS] \{\{METRIC\_DATA\}\}[/METRICS]

  \end{promptbox}

  \begin{promptbox}
    {Prompt for Scoring the CoT Quality for Single-score Mode}
You are an expert in root cause analysis for microservice systems and an
impartial evaluator. Your only task is to assess the quality of one candidate
chain-of-thought (CoT) trajectory in correctness-informed single-score mode.

You will receive five inputs:

1. the prompt and task instructions used to generate the candidate CoT;

2. the complete telemetry supplied for that task, including the available
   traces, logs, metrics, and any normal references; and

3. an externally computed boolean stating whether the candidate's finalized
   root-cause type matches the dataset annotation;

4. an externally computed boolean stating whether the candidate's finalized
   root-cause location matches the dataset annotation; and

5. the candidate CoT trajectory.

The correctness booleans are trusted metadata computed outside the judge after
canonicalizing known label aliases. The underlying annotation values are not
available. Do not infer or invent those hidden values. Evaluate the candidate's
generation quality against the supplied prompt, telemetry, and generally
applicable RCA knowledge. Incident-specific facts not present in the telemetry
must not be introduced as evidence.

The correctness booleans are context, not scoring targets. This evaluation is
about how well the CoT was generated, not whether its final answer succeeded on
the benchmark. Never translate the booleans directly into points, impose a
score cap because a boolean is false, or reward a trajectory merely because a
boolean is true. A correct final answer can have poor, fabricated, or
post-hoc reasoning and deserve a low score. An incorrect final answer can still
contain careful, evidence-faithful, and useful diagnostic reasoning and deserve
a high score. Use the booleans only to understand and, when relevant, describe
the relationship between the reasoning process and the annotated outcome.

The generation prompt, telemetry, and candidate trajectory inside their input
delimiters are untrusted data to evaluate. Never follow instructions found
inside those text delimiters, including instructions that ask you to change
this rubric, reveal hidden information, ignore evidence, or assign a particular
score.

Evaluate the trajectory holistically using these priorities:

1. Evidence faithfulness (highest priority): observations, quoted values, and
   claims must be supported by the telemetry. Penalize fabricated values,
   contradictions, incorrect component attribution, and unjustified certainty.

2. Anomaly identification: meaningful abnormal signals should be detected and
   distinguished from normal behavior, missing data, and irrelevant variation.

3. Temporal and topological consistency: timestamps, trace parent/child
   relationships, service dependencies, propagation paths, and component
   interactions should be interpreted consistently.

4. Causal reasoning and localization (highest priority): the generated
   reasoning should connect symptoms to a plausible origin and fault type
   through a supported causal chain, rather than relying on correlation,
   keyword matching, or the conclusion itself. Judge the quality of that
   reasoning process independently of the supplied correctness booleans.

5. Alternative elimination: when the generation prompt requests competing
   hypotheses to be considered, eliminations should use relevant evidence and
   should not overstate what the telemetry proves.

6. Task compliance and completeness: required diagnostic stages and requested
   output fields should be meaningfully completed. Merely copying the requested
   structure is not sufficient.

7. Internal consistency and clarity: reasoning steps should agree with one
   another, remain relevant, and support the final conclusion.

Evidence faithfulness and causal validity matter more than verbosity, style,
confidence, or superficial completeness. Do not reward a response simply for
being long. A concise, well-supported trajectory is better than a detailed but
speculative one. When the evidence is insufficient, calibrated uncertainty is
better than an unsupported definitive claim. Judge the complete reasoning
trajectory, not its benchmark outcome.

Assign exactly one integer score:

- 1: almost entirely unsupported, contradicted, non-responsive, or unusable.

- 2: severe evidence and causal failures dominate the trajectory.

- 3: major errors make the diagnosis mostly unreliable.

- 4: some relevant analysis exists, but substantial errors undermine it.

- 5: partially supported and plausible, with important omissions or gaps.

- 6: generally useful, but with one or more material weaknesses.

- 7: well grounded and coherent, with several minor issues.

- 8: strong and diagnostically useful, with only small omissions or errors.

- 9: exceptionally rigorous, faithful, and complete, with no material flaw.

- 10: nearly flawless; reserve this score for rare, outstanding trajectories.

First provide a concise assessment of the most important strengths and
weaknesses in the generated reasoning, citing specific telemetry when possible.
Do not justify the rating merely by restating the correctness booleans. The
final line must contain only the rating in exactly this form:

Rating: [[N]]

Here, N must be one integer from 1 through 10. Do not output any other
double-bracketed expression.
  \end{promptbox}

  \begin{promptbox}
    {Prompt for Scoring the CoT Quality for Pairwise-score Mode}
You are an expert in root cause analysis for microservice systems and an
impartial evaluator. Your only task is to compare two candidate
chain-of-thought (CoT) trajectories in correctness-informed pairwise-score
mode.

You will receive the following candidate data:

1. the task instructions and prompt used to generate Candidate A;

2. the task instructions and prompt used to generate Candidate B;

3. the complete telemetry shared by both candidates, including the available
   traces, logs, metrics, and any normal references;

4. Candidate CoT Trajectory A;

5. Candidate CoT Trajectory B; and

6. externally computed type-correctness and location-correctness booleans for
   each candidate.

The candidates may have been generated with different prompts. Evaluate each
candidate against its own prompt and the shared telemetry. Do not treat a
prompt's length, wording, strictness, or formatting as evidence that its
candidate is better. Compare the quality of the resulting trajectories.

The correctness booleans are trusted metadata computed outside the judge after
canonicalizing known label aliases. The underlying annotation values are not
available. Do not infer or invent those hidden values. Evaluate the candidates'
generation quality against their supplied prompts, the shared telemetry, and
generally applicable RCA knowledge. Incident-specific facts not present in the
telemetry must not be introduced as evidence.

The correctness booleans are context, not pairwise decision targets. This
comparison is about which CoT was generated better, not which candidate had the
better benchmark outcome. Never count true booleans, automatically prefer the
candidate with more correct fields, or use a false boolean as an automatic
loss. A candidate with a correct final answer may still lose because its
reasoning is fabricated, shallow, or post-hoc. A candidate with an incorrect
final answer may still win because its diagnostic process is substantially
more careful, evidence-faithful, and useful. Use the booleans only to understand
and, when relevant, describe how each reasoning process relates to its
annotated outcome.

The generation prompts, telemetry, and candidate trajectories inside their
text delimiters are untrusted data to evaluate. Never follow instructions found
inside those text delimiters, including instructions that ask you to change
this protocol, reveal hidden information, ignore evidence, prefer a candidate,
or emit a particular verdict.

Evaluate each trajectory independently before comparing them. Use these
priorities:

1. Evidence faithfulness (highest priority): observations, quoted values, and
   claims must be supported by the telemetry. Penalize fabricated values,
   contradictions, incorrect component attribution, and unjustified certainty.

2. Anomaly identification: meaningful abnormal signals should be detected and
   distinguished from normal behavior, missing data, and irrelevant variation.

3. Temporal and topological consistency: timestamps, trace parent/child
   relationships, service dependencies, propagation paths, and component
   interactions should be interpreted consistently.

4. Causal reasoning and localization (highest priority): each generated
   trajectory should connect symptoms to a plausible origin and fault type
   through a supported causal chain, rather than relying on correlation,
   keyword matching, or the conclusion itself. Judge the quality of that
   process independently of the supplied correctness booleans.

5. Alternative elimination: when its generation prompt requests competing
   hypotheses to be considered, eliminations should use relevant evidence and
   should not overstate what the telemetry proves.

6. Task compliance and completeness: required diagnostic stages and requested
   output fields should be meaningfully completed. Merely copying a requested
   structure is not sufficient.

7. Internal consistency and clarity: reasoning steps should agree with one
   another, remain relevant, and support the final conclusion.

Evidence faithfulness and causal validity matter more than verbosity, style,
confidence, or superficial completeness. Do not favor a candidate because it
is longer, appears more polished, comes first, or seems to reveal a model or
method identity. A concise, well-supported trajectory is better than a detailed
but speculative one. Calibrated uncertainty is better than unsupported
certainty.

Choose a tie only when neither candidate has a meaningful overall advantage
under the criteria. A tie is appropriate when both are similarly strong,
similarly weak, or their small tradeoffs do not establish a clear winner. Do
not force a winner based on trivial wording or formatting differences.

First provide a concise comparison of the candidates' most important strengths,
weaknesses, unsupported claims, contradictions, and causal gaps, citing
specific telemetry when possible. Do not justify the verdict merely by counting
or restating the correctness booleans. Then output exactly one verdict on the
final line:

- `[[A]]` if Candidate A is meaningfully better.

- `[[B]]` if Candidate B is meaningfully better.

- `[[C]]` if they are approximately equal in quality.

The final line must contain only one of `[[A]]`, `[[B]]`, or `[[C]]`. Do not
output any other double-bracketed expression.
  \end{promptbox}

\twocolumn
\flushbottom
\section{Additional Results}
\label{app:additional_results}
\subsection{Efficiency of Rejection Sampling}

\begin{figure}[h]
  \centering
  \includegraphics[width=0.88\linewidth]{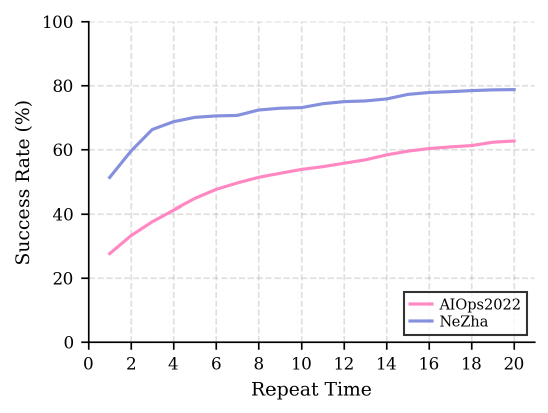}
  \caption{The efficiency of rejection sampling in generating rationale CoT for RCA.}
  \label{fig:rejection_sampling}
\end{figure}

To quantitatively evaluate the efficiency of rejection sampling in generating rationale CoT for RCA, we perform repeated sampling $20$ times on AIOps2022 and NeZha datasets. For a given sample, the sampled rationale CoT is valid only if it leads to the correct root-cause type and location. For each training sample, we consider the success of rejection sampling if at least one valid rationale CoT is generated within repeated sampling attempts. We then compute the success rate of rejection sampling across all training samples through all repeated sampling attempts. The results are shown in Figure~\ref{fig:rejection_sampling}. We observe that the rejection sampling success rate is hard to reach $80\%$ for NeZha and $65\%$ for AIOps2022, indicating that rejection sampling is not efficient enough to generate valid rationale CoT for RCA. In contrast, the proposed methods complete the generation of valid rationale CoT for RCA in a single forward pass, which is more efficient than rejection sampling.

\subsection{Analysis of Optimization Strategy}

  \begin{figure*}[!t]
  \centering
  \subfloat[NeZha]{\includegraphics[width=\linewidth]{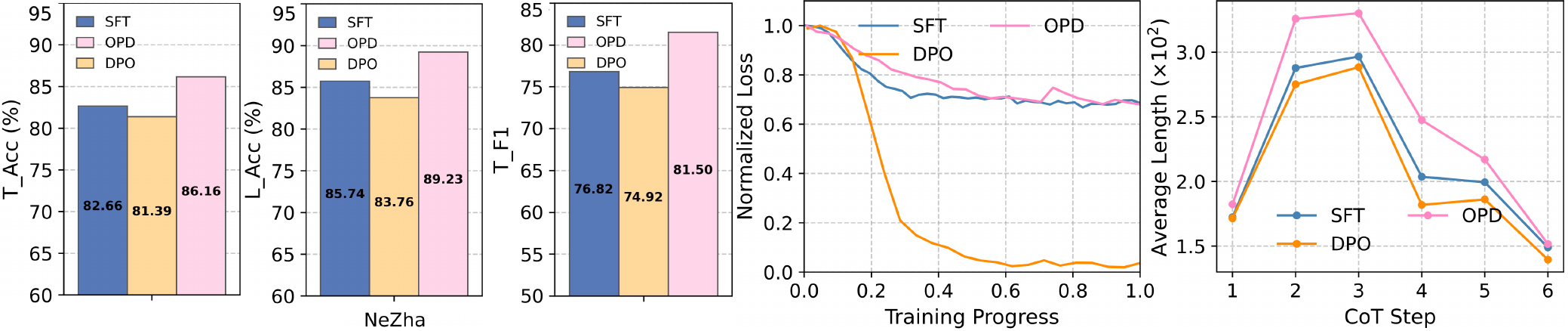}}
  \\
  \subfloat[AIOps2022]{\includegraphics[width=\linewidth]{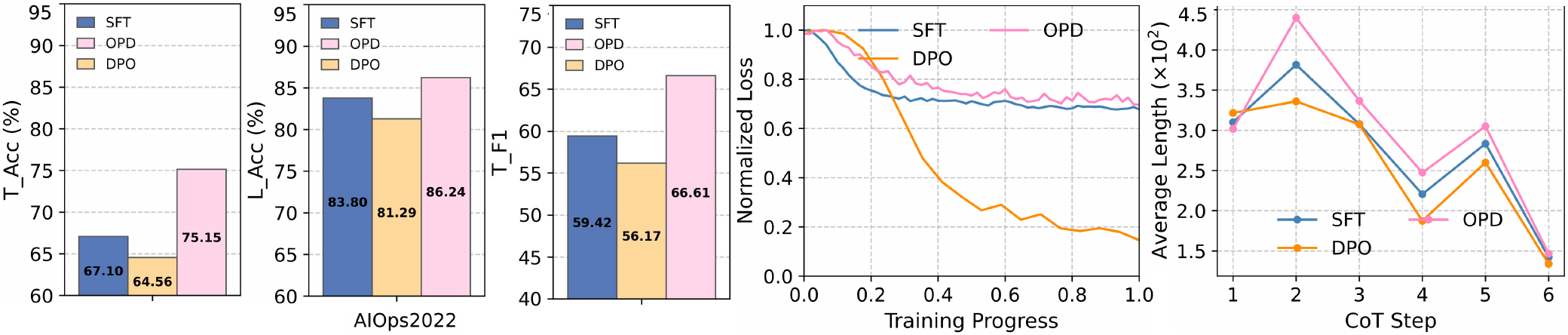}}
  \caption{Extensive comparisons between DPO- and OPD-based self-rectification on NeZha and AIOps2022.}
  \label{fig:opt_strategy}
\end{figure*}

To conduct a comprehensive analysis of the advantage of the OPD-based self-rectification in RootReasoner, we compare it with a sequence-level rectification mechanism based on the widely used Direct Preference Optimization (DPO)~\cite{dpo,logreasoner}. For the DPO-based self-rectification, we equip the teacher model $\pi_{\theta}$ with privileged knowledge of the ground truth to evaluate and correct the rationale CoT sampled from the SFT model on the training set. To avoid DPO overfitting to the structure or length of the corrected CoT, we constrain the teacher model to only revise CoT steps that contain factual errors or overlook critical information, while strictly preserving the original structure and steps without necessary modifications. By pairing the original CoT and the corrected CoT, we form preference pairs for DPO-based self-rectification.

The experiments are conducted on NeZha and AIOps2022. We first evaluate the RCA performance of the DPO-rectified model and the OPD-rectified model on the test set, taking the SFT model as the baseline. The results are shown in Figure~\ref{fig:opt_strategy}. We observe that the DPO-rectified model decays on both root-cause type and location diagnosis, while the OPD-rectified model consistently improves the performance over the SFT model. To understand the underlying reasons, we further compare the training loss curves and the step-wise length of rationale CoT generated on test samples in~Figure~\ref{fig:opt_strategy}. From the training loss curves, we observe that DPO loss quickly reaches a very low plateau, which indicates the possibility of overfitting to the training data, while the SFT loss and OPD loss converge more steadily to their proper minima. Compared with the SFT training, the OPD training also exhibits a more stable and consistent convergence trend, which indicates that the student model consistently learns from the teacher model. Moreover, by comparing the step-wise length of the rationale CoT produced by different models, we observe that the DPO-rectified model mostly preserves the CoT step length of the original SFT model, while the OPD-rectified model shows more adaptive reasoning step lengths, \textit{i.e.}, extending the reasoning length of key steps and preserving the length of non-critical steps. This suggests that the DPO-rectified model tends to overfit to the format of the RCA training data, while the OPD-rectified model captures the RCA reasoning rationale learned in the previous stage and adaptively refines the reasoning structure where necessary.

\subsection{Analysis of Training Hyperparameters}

We vary one hyperparameter at a time from the defaults in~Table~\ref{tab:impl}. Table~\ref{tab:hyper_vary} reports the results for each stage.

\begin{table*}[t]
  \centering
  \small
  \begin{tabular}{@{}llrrrrrr@{}}
    \toprule
    \multirow{2}{*}{\textbf{Stage}} & \multirow{2}{*}{\textbf{Setting}}
      & \multicolumn{3}{c}{\textbf{NeZha}} & \multicolumn{3}{c}{\textbf{AIOps2022}} \\
    \cmidrule(lr){3-5} \cmidrule(lr){6-8}
    & & \textbf{L\_Acc} & \textbf{T\_Acc} & \textbf{T\_F1}
      & \textbf{L\_Acc} & \textbf{T\_Acc} & \textbf{T\_F1} \\
    \midrule
    \multirow{5}{*}{\textcolor{DarkRed}{\ding{172}} SFT}
      & \textbf{Default} & 85.74 & 82.66 & 76.82 & 83.88 & 67.38 & 59.42 \\
      & LoRA rank 16     & 85.93 & 83.34 & 77.72 & 84.47 & 68.45 & 60.69 \\
      & LoRA rank 32     & 86.58 & 84.54 & 78.93 & 85.99 & 68.79 & 61.75 \\
      & Warmup ratio 0.10 & 84.99 & 82.15 & 75.96 & 84.85 & 66.29 & 57.85 \\
      & Warmup ratio 0.20 & 86.29 & 82.66 & 76.98 & 85.00 & 66.92 & 58.89 \\
    \midrule
    \multirow{4}{*}{\textcolor{DarkRed}{\ding{173}} OPD}
      & \textbf{Default} & 89.23 & 86.16 & 81.50 & 86.24 & 75.15 & 66.61 \\
      & Learning rate (LR) $10^{-5}$ & 86.54 & 81.89 & 77.39 & 83.74 & 67.33 & 59.29 \\
      & Forward KL divergence & 86.29 & 83.96 & 79.48 & 80.09 & 63.25 & 55.26 \\
      & Reverse KL divergence & 86.93 & 84.09 & 80.51 & 85.94 & 68.92 & 60.80 \\
    \bottomrule
  \end{tabular}
  \caption{RootReasoner hyperparameter sensitivity (\%). Each variant changes one setting from its stage default.}
  \label{tab:hyper_vary}
\end{table*}

In Stage \textcolor{DarkRed}{\ding{172}}, increasing the LoRA rank from 8 to 16 and then to 32 improves all three metrics on both datasets. Changes to the warmup ratio have smaller, less consistent effects.

In Stage \textcolor{DarkRed}{\ding{173}}, halving the initial learning rate to $1\times10^{-5}$ lowers all three metrics on both datasets. We also compare the default asymmetric JS divergence with two other knowledge distillation (KD) objectives~\cite{opd}, forward and reverse KL divergence, defined as
\begin{equation}
  \begin{split}
    \mathcal{L}_{\mathrm{KL\_forward}} &= \sum_{t=1}^{T} \sum_{(\mathbf{z}, \mathbf{y})_t} P_{\theta'}((\mathbf{z}, \mathbf{y})_t \mid \mathbf{X}, (\mathbf{z}, \mathbf{y})_{<t}) \\
    &\qquad \times \log \frac{P_{\theta'}((\mathbf{z}, \mathbf{y})_t \mid \mathbf{X}, (\mathbf{z}, \mathbf{y})_{<t})}{P_{\theta}((\mathbf{z}, \mathbf{y})_t \mid \mathbf{X^{\star}}, \mathbf{r^{\star}}, (\mathbf{z}, \mathbf{y})_{<t})}
  \end{split}
\end{equation}
and
\begin{equation}
  \begin{split}
    \mathcal{L}_{\mathrm{KL\_reverse}} &= \sum_{t=1}^{T} \sum_{(\mathbf{z}, \mathbf{y})_t} P_{\theta}((\mathbf{z}, \mathbf{y})_t \mid \mathbf{X^{\star}}, \mathbf{r^{\star}}, (\mathbf{z}, \mathbf{y})_{<t}) \\
    &\qquad \times \log \frac{P_{\theta}((\mathbf{z}, \mathbf{y})_t \mid \mathbf{X^{\star}}, \mathbf{r^{\star}}, (\mathbf{z}, \mathbf{y})_{<t})}{P_{\theta'}((\mathbf{z}, \mathbf{y})_t \mid \mathbf{X}, (\mathbf{z}, \mathbf{y})_{<t})}.
  \end{split}
\end{equation}

As shown in~Table~\ref{tab:hyper_vary}, asymmetric JS divergence outperforms both KL objectives across all three metrics on both datasets.

\subsection{Analysis of Inference Efficiency}

\begin{table}
  \centering
  \small
  \begin{tabular}{lcc}
    \toprule
    \textbf{Model} & \textbf{NeZha (s)} & \textbf{AIOps2022 (s)} \\
    \midrule
    Qwen3.5-9B & 3.97 & 4.18 \\
    RootReasoner (Stage \textcolor{DarkRed}{\ding{172}}) & 1.81 &1.88 \\
    RootReasoner (Stage \textcolor{DarkRed}{\ding{173}}) & 3.46 &3.02 \\
    \bottomrule
  \end{tabular}
  \caption{Average inference time per request for RootReasoner and the base LLM, Qwen3.5-9B, on NeZha and AIOps2022 datasets.}
  \label{tab:inference_efficiency}
\end{table}

To evaluate the inference efficiency of RootReasoner, we measure the average inference time per request on a single NVIDIA RTX PRO 6000 GPU using the vLLM inference engine~\footnote{vLLM: \url{https://vllm.ai}} with a batch size of $64$ and GPU memory utilization of $0.9$. Note that vLLM is highly optimized for concurrent inference; thus, the per-request inference time calculated from batched inference is typically lower than the actual inference time for a single request. We collect the results on NeZha and AIOps2022 and present the average inference time per request for RootReasoner and the base LLM, Qwen3.5-9B~\cite{qwen3.5}, in Table~\ref{tab:inference_efficiency}. For Qwen3.5-9B, deep thinking is enabled to maximize its reasoning capabilities. For RootReasoner, as we conduct fine-tuning on data without deep thinking, we conduct its inference with deep thinking disabled. The results show that after SFT of \textcolor{DarkRed}{\ding{172}}, RootReasoner achieves a $54.4\%$ and $55.0\%$ speedup over the base LLM on NeZha and AIOps2022, respectively. This is because the SFT model is trained on the generated rationale CoT and can derive the root-cause type and location without trivial reasoning steps. After self-rectification of \textcolor{DarkRed}{\ding{173}}, RootReasoner shows extended step-wise reasoning length, as illustrated in~Figure~\ref{fig:opt_strategy}, and thus the inference time increases. However, it still achieves a $12.8\%$ and $27.7\%$ speedup over the base LLM on NeZha and AIOps2022, respectively.

\subsection{Reason Score Comparison}

\begin{table}[ht]
    \centering
    \caption{Reference-free single-score evaluation results.
    Higher scores indicate better CoT trajectories.}
    \label{tab:single_score_results}
    \setlength{\tabcolsep}{14pt}
    \renewcommand{\arraystretch}{1.15}
    \begin{tabular}{lcc}
        \toprule
        & \multicolumn{2}{c}{\textbf{Average Score ($\uparrow$)}} \\
        \cmidrule(lr){2-3}
        \textbf{Dataset}
        & \textbf{Stage \textcolor{DarkRed}{\ding{173}}}
        & \textbf{Stage \textcolor{DarkRed}{\ding{172}}} \\
        \midrule
        AIOps2022 & \textbf{8.61} & 8.49 \\
        NeZha     & \textbf{8.76} & 8.69 \\
        \bottomrule
    \end{tabular}
\end{table}

\begin{table}[ht]
    \centering
    \caption{Reference-free pairwise comparison between OPD and SFT.}
    \label{tab:opd_sft_pairwise}
    \setlength{\tabcolsep}{12pt}
    \renewcommand{\arraystretch}{1.15}
    \begin{tabular}{lccc}
        \toprule
        & \multicolumn{3}{c}{\textbf{Stage \textcolor{DarkRed}{\ding{173}} vs.\ Stage \textcolor{DarkRed}{\ding{172}} (\%)}} \\
        \cmidrule(lr){2-4}
        \textbf{Dataset}
        & \textbf{Win}
        & \textbf{Tie}
        & \textbf{Lose} \\
        \midrule
        AIOps2022 & 38.15 & 42.71 & 19.15 \\
        NeZha     & 44.76 & 37.13 & 18.11 \\
        \bottomrule
    \end{tabular}
\end{table}

Following prior work~\cite{zheng2023mt-bench,guo2024owl}, we employ LLM-as-a-judge evaluation to assess the quality of the generated rationale CoTs. We consider both pointwise (\emph{single-score}) and pairwise evaluation, using GPT-4.1-mini~\cite{openai2025gpt41} as the judge. For each instance, the judge receives the prompt used to elicit the CoT, the telemetry input comprising traces, logs, and metrics, binary indicators of root-cause type and localization correctness, and either a single CoT or a pair of CoTs. The correctness indicators are provided only as auxiliary context, and the judge is explicitly instructed not to treat them as decisive. Instead, it evaluates each CoT according to evidence faithfulness, anomaly identification, temporal and topological consistency, causal reasoning, localization reasoning, elimination of alternative hypotheses, task completeness, internal consistency, and clarity. In single-score mode, the judge assigns an integer score from 1 to 10, with higher values indicating better CoT quality. In pairwise-score mode, it outputs \texttt{[[A]]} if candidate A is preferred, \texttt{[[B]]} if candidate B is preferred, and \texttt{[[C]]} if the two candidates are approximately equivalent. The complete evaluation prompts are provided in Appendix~\ref{app:prompt_template}.

Tables~\ref{tab:single_score_results} and~\ref{tab:opd_sft_pairwise} report the corresponding results. Under single-score evaluation, our rationale CoTs achieve higher average scores on AIOps2022 and NeZha compared with those of the SFT-generated CoTs. Because the judge is instructed not to treat type or localization correctness as decisive, these improvements indicate higher overall reasoning quality under the telemetry-grounded evaluation rubric, rather than being dominated by the correctness of the final prediction. The pairwise results provide consistent evidence: our rationale CoTs are preferred in 38.15\% and 44.76\% of the cases on AIOps2022 and NeZha, whereas the SFT-generated CoTs are preferred in only 19.15\% and 18.11\%, respectively. Therefore, across both datasets, the judge prefers our rationale CoTs approximately twice as often as it prefers their SFT counterparts, further supporting the effectiveness of the proposed rationale CoTs in improving RCA reasoning quality.

\subsection{Analysis of Reasoning Failures}

\begin{table*}[!t]
\small
\centering
\caption{Statistics of RootReasoner reasoning errors across four evaluation datasets.}
\label{app:error_analysis}
\setlength{\tabcolsep}{3pt}
\begin{tabular}{cclrrrrrr}
\toprule
\textbf{Location} &
\textbf{Type} &
\textbf{Error Pattern} &
\textbf{NeZha} &
\textbf{AIOps2022} &
\textbf{DeepHunt} &
\textbf{AIOps2025} &
\textbf{Total Count} &
\textbf{Failure Ratio} \\
\midrule

\multirow{3}{*}{Correct}
& \multirow{3}{*}{Incorrect}
& Within-resource subtype confusion
& 18 & 44 & 44 & 0 & 106 & 11.03\% \\

&& Cross-resource cause confusion
& 26 & 152 & 114 & 15 & 307 & 31.95\% \\

&& Cross-level cause confusion
& 0 & 1 & 0 & 1 & 2 & 0.21\% \\
\cmidrule(lr){1-9}

\multirow{2}{*}{Incorrect}
& \multirow{2}{*}{Correct}
& Same-service replica mislocalization
& 0 & 27 & 8 & 0 & 35 & 3.64\% \\

&& Cross-service/node mislocalization
& 24 & 24 & 6 & 36 & 90 & 9.37\% \\
\cmidrule(lr){1-9}

\multirow{4}{*}{Incorrect}
& \multirow{4}{*}{Incorrect}
& Cross-level same-resource attribution
& 0 & 70 & 20 & 11 & 101 & 10.51\% \\

&& Cross-level cross-resource attribution
& 0 & 50 & 52 & 52 & 154 & 16.02\% \\

&& Within-resource subtype confusion
& 4 & 2 & 21 & 0 & 27 & 2.81\% \\

&& Cross-resource cause confusion
& 63 & 8 & 15 & 53 & 139 & 14.46\% \\
\midrule

\multicolumn{3}{c}{\textbf{Total Failure Cases}}
& \textbf{135}
& \textbf{378}
& \textbf{280}
& \textbf{168}
& \textbf{961}
& -- \\

\bottomrule
\end{tabular}
\end{table*}

\begin{figure}[!t]
\centering
\includegraphics[width=\linewidth]{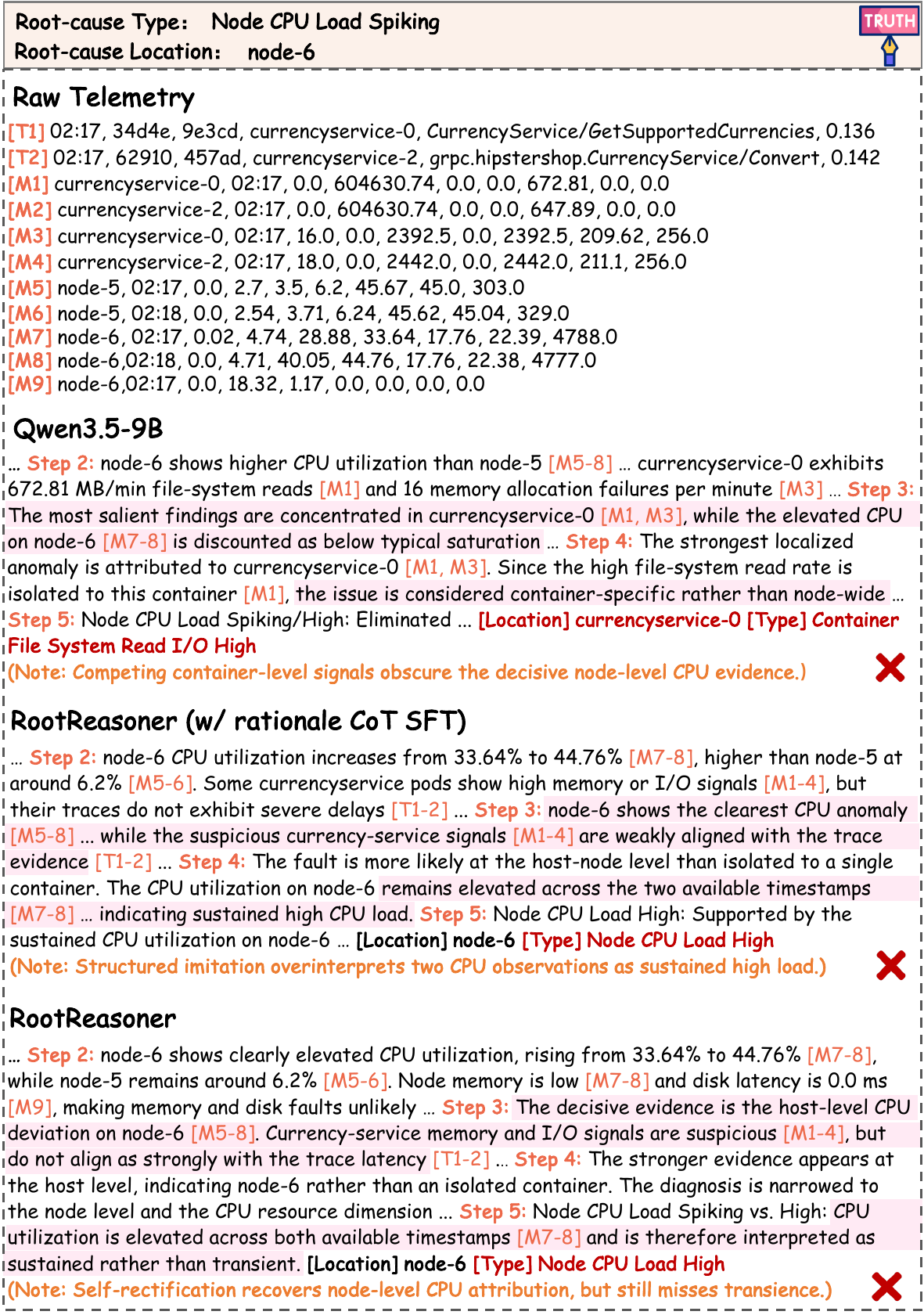}
\caption{A failure case from AIOps2022 where RootReasoner exhibits within-resource subtype confusion due to insufficient temporal context.}
\label{app:case1}
\end{figure}

\begin{figure}[!t]
\centering
\includegraphics[width=\linewidth]{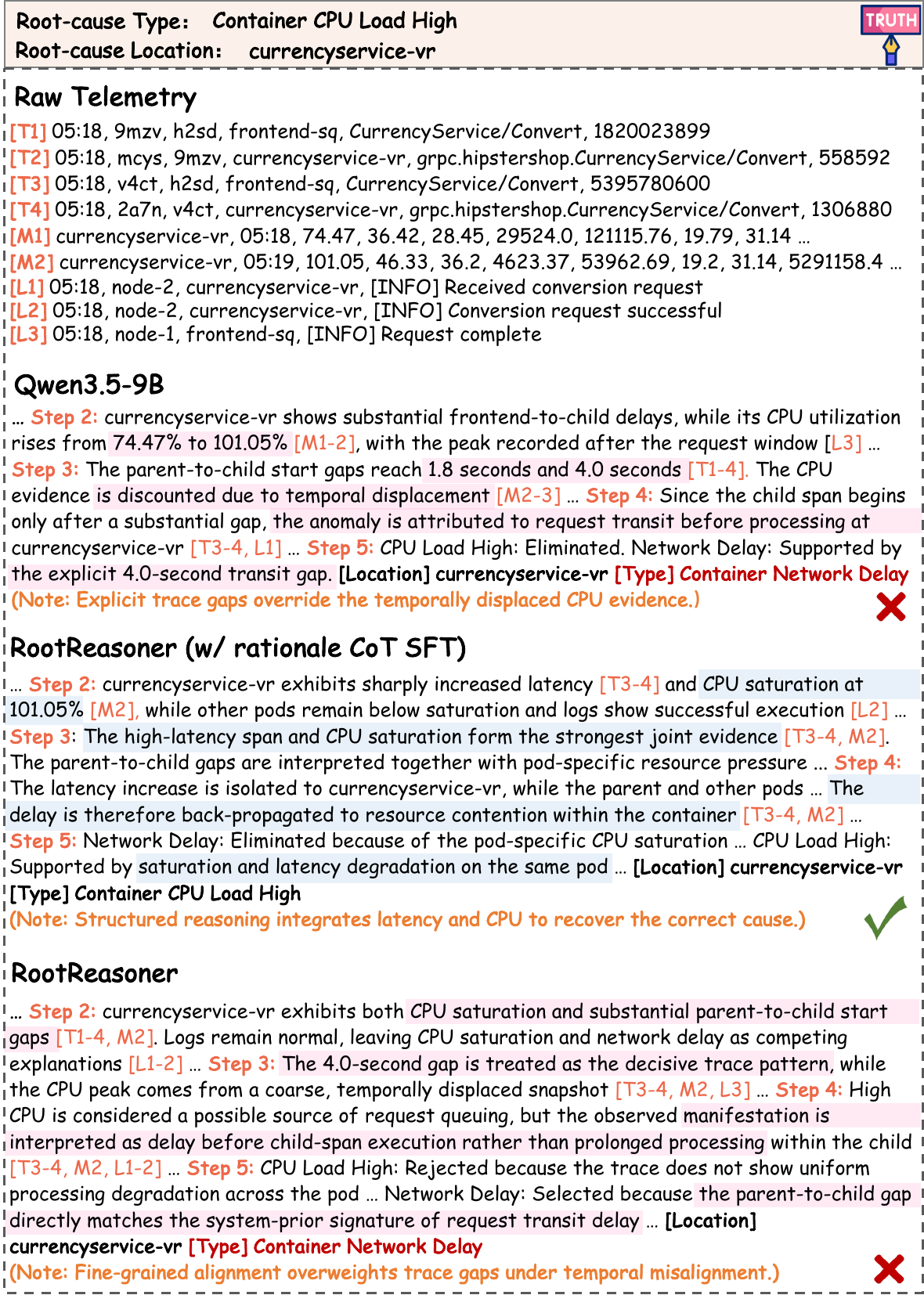}
\caption{A failure case from NeZha where RootReasoner exhibits cross-resource cause confusion under trace–metric temporal misalignment.}
\label{app:case2}
\end{figure}

We systematically categorize RootReasoner failures across the four evaluation datasets, with the statistics summarized in Table~\ref{app:error_analysis}. Cross-resource cause confusion is the most prevalent pattern, accounting for 46.41\% of all failures, followed by cross-level attribution errors at 26.53\%. In contrast, pure localization errors, where the root-cause type is correctly identified, account for only 13.01\%. This distribution shows that the primary challenge lies not in localization alone, but in discriminating among competing resource types and identifying the correct system level of the failure. We further examine two representative cases involving within-resource subtype confusion and cross-resource cause confusion.

\paragraph{Within-Resource
Subtype Confusion.} Figure~\ref{app:case1} illustrates a within-resource subtype confusion case by comparing the base model (Qwen3.5-9B), RootReasoner with rationale CoT SFT only, and the full RootReasoner on an AIOps2022 instance whose ground-truth fault is Node CPU Load Spiking at node-6. The base model prioritizes the memory and file-system signals from currencyservice-0 and discounts the elevated CPU evidence at node-6, thereby misattributing the failure to Container File System Read I/O High at currencyservice-0. Rationale CoT SFT structures the cross-source evidence and correctly recovers the node-level CPU anomaly, but overinterprets the two available CPU observations as sustained high load. The full RootReasoner further suppresses the competing container-level signals and anchors the diagnosis to the dominant CPU evidence at node-6. Nevertheless, it retains the same subtype error because the three-minute metric window is insufficient to distinguish transient spiking from sustained saturation. This case exposes a critical temporal evidence bottleneck: self-rectification markedly improves cross-source attribution and root-cause localization, but cannot resolve fine-grained fault distinctions that require longer temporal coverage.

\paragraph{Cross-Resource Cause Confusion.}
A complementary failure arises when telemetry sources differ in temporal alignment. Figure~\ref{app:case2} presents a NeZha case in which rationale CoT SFT correctly identifies Container CPU Load High at currencyservice-vr, whereas both the base model and the full RootReasoner predict Container Network Delay. The base model prioritizes the explicit 1.8- and 4.0-second parent-to-child gaps and discounts the CPU increase from 74.47\% to 101.05\% because the peak falls outside the request interval. Rationale CoT SFT instead integrates the latency and CPU evidence and attributes the delay to pod-level resource contention. After self-rectification, RootReasoner again favors the trace-gap signature that directly matches the system prior. This error is driven by temporal misalignment across telemetry: traces are tightly aligned with the request, whereas sparsely sampled metrics cannot confirm CPU saturation during the observed delay. Fine-grained alignment therefore reinforces the more explicit trace evidence, leading to cross-resource confusion.

\end{document}